\documentclass[letterpaper]{article} 
\usepackage[preprint]{aaai2027}%
\usepackage[hyphens]{url}  
\usepackage{graphicx} 
\usepackage{natbib}  
\usepackage{caption} 
\usepackage{booktabs}
\usepackage{multirow}
\usepackage{amsmath}
\usepackage{amssymb}
\usepackage{amsthm}

\title{Filter, Learn, Anchor: Verified Transition Amplification\\for Recursive Synthetic Data}
\author{
    Aarav Kulshrestha\textsuperscript{\rm 1,2},
    Saisriram Lanke\textsuperscript{\rm 2},
    Tarun Srinivasan Muthumari\textsuperscript{\rm 3},
    Sai Mihir Ganapuram\textsuperscript{\rm 4},
    Shivank Garg\textsuperscript{\rm 5}
}
\affiliations{
    \textsuperscript{\rm 1}AidenAI\\
    \textsuperscript{\rm 2}Algoverse AI Research, US\\
    \textsuperscript{\rm 3}Fremont Unified School District, US\\
    \textsuperscript{\rm 4}Independence High School, US\\
    \textsuperscript{\rm 5}Algoverse AI Research, IN\\
    a.kulshrestha.research@gmail.com, saisriram.lanke@gmail.com, tarunsrinivasan1213@gmail.com,
    sai.mihir.ganapuram@gmail.com, shivankgarg21@gmail.com
}

\begin{document}

\maketitle

\begin{abstract}
When generators are trained recursively on their own outputs, they lose diversity, and the usual safeguard is
subtractive: a verifier discards invalid samples. We study a constructive alternative, verified transition
amplification: a learned transition model extends existing states move by move, a symbolic rules engine certifies
every step, and the new states join the generator's training data. In a pre-registered Othello study (7 seeds, 60
rounds of recursive training), amplifying real positions preserved the generator's full coverage of held-out human
positions (retention 1.01), non-inferior to real-data replay while adding new, verified states; the same generator
with subtractive gating alone retained 0.64. Amplifying the generator's own boards instead exposed a failure that
verification cannot see: every step was exact and realism held, yet coverage fell to 0.37 as the data drifted along
the game's arrow of time into end-game positions, refuting our primary hypothesis. An exact accounting of this forward
push reconstructs the observed shift in the training pools. Follow-up runs (7 and 3 seeds) show that the push is hard
to cancel: backward moves shifted the collapse toward the opening, and an exact Metropolis--Hastings correction
stopped the drift but did not restore collapsed distributions. Verification guarantees each step; where amplification
starts decides whether the distribution survives.
\end{abstract}

\section{Introduction}\label{sec:intro}

Foundation models are increasingly trained on data that earlier models produced. When a generator is trained
repeatedly on its own outputs, it degrades: rare cases disappear first and the distribution narrows
\cite{shumailov2024collapse,alemohammad2024mad}. Two remedies dominate. Keeping real data in the training mix bounds
the damage \cite{bertrand2024stability,gerstgrasser2024inevitable}, and filtering synthetic data with a verifier lets
it help rather than hurt \cite{feng2025verification}, within limits set by the verifier's own biases
\cite{yi2026escaping}. Verification is especially attractive in neurosymbolic settings, where a rules checker,
compiler or proof checker can certify outputs exactly. But in these remedies verification is subtractive: it can
reject a bad sample, and it cannot supply what the generator has stopped producing.

\begin{figure*}[t]
\centering
\includegraphics[width=\textwidth]{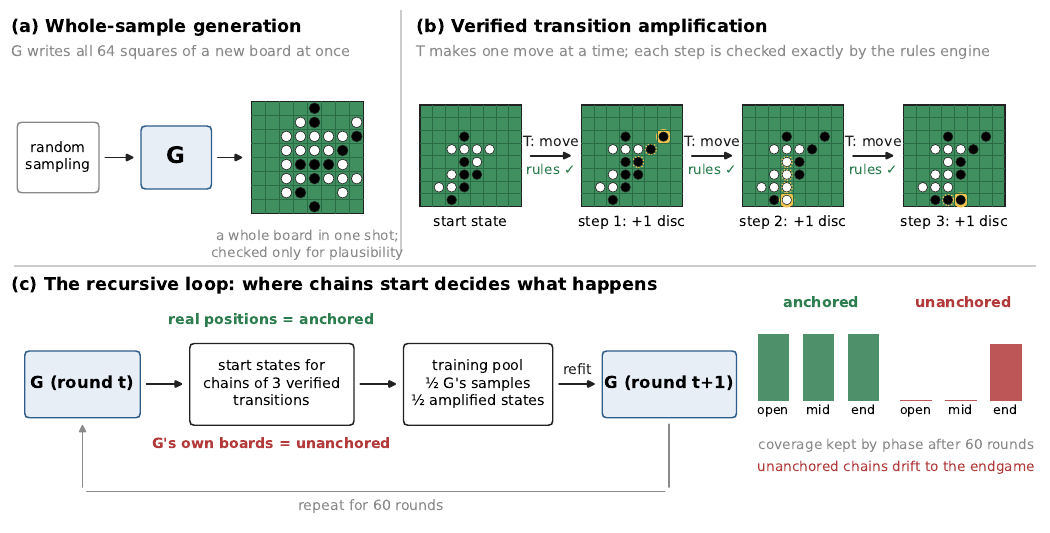}
\caption{(a) A whole-sample generator $G$ writes every square of a new board at once, and its boards can only be
checked for plausibility. (b) A transition model $T$ makes one move at a time from an existing board, and the rules
engine accepts each step only if it is exactly right. (c) Each round, chains of up to three verified transitions are added
to the generator's training pool. Started from real positions (anchored), the generator keeps coverage in every game
phase; started from its own boards (unanchored), it drifts into the endgame.}
\label{fig:concept}
\end{figure*}

We study a constructive alternative. In verified transition amplification, a learned transition model $T$ takes an
existing state, proposes a move and the resulting state, and a symbolic rules engine accepts the step only if it is
exactly right. Chains of accepted steps turn each start state into new, valid states, which are added to a
whole-sample generator $G$'s training data (Figure~\ref{fig:concept}). In Othello,
validity is decidable and the disc count places every state along the game, which makes the question precise.

Our results come in two parts. First, constructive amplification works when it starts from real positions: the
generator keeps its full coverage, where the same generator with subtractive gating alone loses about a third of it,
and every added state is a rule-verified extension of a real position. Second, the same amplifier fails in a way
verification cannot see when it starts from the generator's own outputs: every step passes the rules engine and
per-sample quality looks fine, yet within 60 rounds the generator produces almost nothing but end-game positions.
Step-level verification certifies each transition, not the distribution those transitions build.

\paragraph{Contributions.}
\begin{enumerate}
\item A pre-registered comparison, with an exact validity oracle, showing that constructive amplification from real
states preserves coverage (non-inferior to real-data replay) where subtractive gating alone retains 0.64.
\item A failure invisible to verification: applied to the generator's own outputs, the same amplifier collapses
coverage while every step is exact and per-sample realism and novelty hold up, refuting our pre-registered primary
hypothesis.
\item The mechanism: transitions that only move forward ratchet a self-trained generator along the game's arrow of time.
An exact accounting reconstructs the realized training pools to within 0.09 discs, and three follow-up runs show that
removing the forward push does not by itself restore coverage.
\item Evidence that validity does not imply realism: learned move choices, executed by the engine, keep chains
realistic where uniform legal moves drift, and $T$ applies the rules exactly to never-seen and symmetry-transformed
positions, far beyond a prompted 14B foundation model.
\end{enumerate}

\section{Related work}\label{sec:related}

Our work sits where recursive training on synthetic data, verification of synthetic data and data generation with
learned transitions meet; Appendix~\ref{app:C-related} (Table~\ref{tab:related}) summarizes how the closest work
differs along the axes our experiments vary.

\paragraph{Collapse and real data.} Recursive training erodes the tails of the distribution
\cite{shumailov2024collapse,dohmatob2024tale}, and keeping, mixing or accumulating real data prevents collapse
\cite{alemohammad2024mad,bertrand2024stability,gerstgrasser2024inevitable,kazdan2025thrive}, so that replay preserves
coverage in our study is expected; we use it as a baseline. Prior work does not isolate the role of the start state
when data is built from existing states: our anchored and unanchored arms share the amplifier and the real-data budget
and differ only in where chains begin.

\paragraph{Verification and constructive generation.} Selecting synthetic samples with a verifier
\cite{feng2025verification}, whose long-run gains are bounded by the verifier's own biases \cite{yi2026escaping}, or
correcting them with expert knowledge \cite{gillman2024selfcorrecting} acts on whole samples. Constructive, verified
generation exists elsewhere: a symbolic engine generates verified theorems as training data
\cite{trinh2024alphageometry}, self-play produces rule-checked games on which a policy is retrained recursively
\cite{silver2018alphazero}, and coverage-guided fuzzing builds inputs by verified mutation, analysed as a Markov chain
\cite{boehme2016fuzzing}. None of these uses a learned transition model to amplify a generator's training data, and
self-play optimizes a reward rather than fidelity to a data distribution. Our gate certifies each construction step
exactly, and we show that, without anchoring, it still does not preserve coverage.

\paragraph{Learned transitions on real states.} Branched rollouts of a learned model from real states are standard in
model-based reinforcement learning \cite{janner2019mbpo,lai2020bmpo}, and editing real data avoids collapse in language
models \cite{zhu2025toedit}. We use branched, verified transitions as training data for a recursively retrained
generator and show what changes when branching starts from generated states. Our drift is an instance of the
requirement that iterating a learned kernel preserves the data distribution only if that distribution is stationary
for the kernel \cite{bengio2013dae}.

\paragraph{Othello and metrics.} Othello is an established testbed for world models in sequence models
\cite{li2023othello,nanda2023linear,vafa2024worldmodel}; we use transition models as data amplifiers rather than
probing their representations. We measure realism and coverage with nearest-neighbour precision
\cite{kynkaanniemi2019precision} and density and coverage \cite{naeem2020coverage}.

\section{Setup}\label{sec:setup}

\paragraph{Data.} We use 12,731 human Othello games from the WTHOR database \cite{wthor}, split into 10,184 / 1,273 /
1,274 games for training, validation and test. Each run's real data is a fixed set of 2,000 training games (the seed
games). WTHOR stores every game in a canonical orientation in which it opens with the same first move (f5), so
positions reached from other openings never occur in the data.

\paragraph{Models.} $G$ is a decoder-only transformer (width 256, 6 layers, 8 heads; 4.76M parameters) that generates a
whole board, square by square. $T$ has the same architecture (4.81M parameters); it reads a board and outputs a move
followed by the full 64-square next board, conditioned on that move, and the engine never computes $T$'s effect for
it. Both are trained on the seed games: $G$ on positions, $T$ on (position, move, next position) triples.

\paragraph{Gates.} The rules engine provides two symbolic gates. \emph{transition\_valid} accepts a step only if $T$'s
move is legal and its next board equals the engine's result exactly. \emph{board\_valid} accepts a board that is
plausible (centre squares occupied, a feasible disc count, all discs connected); it does not certify that the board is
reachable in a real game. A verified chain is therefore certified step by step from its start; when the start is one
of $G$'s boards, its reachability from the initial position is not certified.

\paragraph{Recursive loop.} Round 0 trains $G$ on the seed data; in each of rounds 1--59, $G$ is retrained on a pool of
30,000 boards generated in the previous round, replacing the previous pool, and then sampled. A chain stops after up
to $d = 3$ accepted steps, at a finished game or at its first rejection, and contributes its last accepted state; a
chain rejected at its first step is replaced by a chain from a fresh start, and finished games are not used as starts.
The arms differ only in where half of the pool comes from (Table~\ref{tab:arms}).

\begin{table}[t]
\centering
\footnotesize
\setlength{\tabcolsep}{3pt}
\begin{tabular}{@{}p{0.75in}p{1.30in}p{0.40in}p{0.52in}@{}}
\toprule
Arm & Second half of $G$'s pool & Real anchors & Learned transitions \\
\midrule
$G$ alone & $G$'s own gated boards & no & no \\
$T$ on $G$'s boards & depth-3 gated $T$ chains from $G$'s own gated boards & no & yes \\
Replay & real seed positions & yes & no \\
$T$ on real states & depth-3 gated $T$ chains from real seed positions & yes & yes \\
Frozen $G_0$ & boards from $G$'s round-0 snapshot & (indirect) & no \\
Shuffled $T$ & chains from $G$'s gated boards by a $T$ trained with randomized inputs (board\_valid gate only) & (indirect) & no conditional structure \\
Random $T$ & depth-3 chains of random legal moves from $G$'s gated boards & no & no (valid, unlearned) \\
\bottomrule
\end{tabular}
\caption{Arms of the recursive loop. In rounds 1--59, every arm refits $G$ on a pool of 30,000 boards, half of which
come from the source listed.}
\label{tab:arms}
\end{table}

The first four arms form a $2\times2$ design crossing real anchors with learned transitions. Frozen $G_0$ supplies the
same real-data information in whole-board form. Shuffled $T$ sees the same transitions with each input replaced by a
random state redrawn every batch. At round 0, before recursive training began, measured input dependence in the trained Shuffled $T$ was low in every seed (total-variation distance at most 0.0046, below the 0.05 threshold). Because frozen $G_0$ and shuffled $T$ are themselves derived from the seed games, comparing them with
unanchored $T$ (C2) contrasts anchored with unanchored sources, not learned with unlearned structure; we treat this as
a design limitation. $T$ is frozen after round 0 in every arm, and every arm of a seed starts from byte-identical
round-0 models.

\paragraph{Metrics.} Each round, 2,000 samples from $G$ are compared with a fixed reference of 2,000 held-out positions
that occur in no seed game and no chain start (up to symmetry), stratified by game phase (opening 0--19 plies, middle
20--39, end 40+). \emph{Realism} is $k$-nearest-neighbour precision, \emph{coverage} is the fraction of reference
positions with a generated board in their neighbourhood \cite{naeem2020coverage}, and \emph{novelty} is the fraction
of generated boards absent from the seed games (up to the 8 symmetries). The endpoint is \emph{retention}: the mean
of a metric over rounds 50--59 divided by its round-0 value.

\paragraph{Pre-registration and statistics.} The design, hypotheses, endpoints, analysis code and the authors'
predictions were frozen and hashed before main-study data were collected. The main study's primary metric and endpoint window were chosen after the predecessor study, whose results informed them, and frozen before any main-study data were collected. Seven fresh seeds (5--11) were used. Contrasts use
a one-sided exact paired sign-flip test across seeds, with 95\% confidence intervals from inverting the same test; the
smallest effect of interest is 0.05. The primary test (C1a: $T$ on $G$'s boards vs $G$ alone, on coverage retention,
with realism required to be non-inferior) is a family of one at $\alpha = 0.05$; the controls (C2) form a second
family with Holm correction. Non-inferiority uses a one-sided bound at 0.05 with margin 0.05. Every result is reported
with its pre-registered label; descriptive and post hoc analyses are marked as such. The predecessor study (3 seeds)
used a two-sided one-sample $t$-test on per-seed paired differences in retention (round 59 over round 0), with Holm
correction within each family and $t$-based intervals at the Holm-adjusted level.

\paragraph{Follow-up runs.} Each follow-up was registered as a dated amendment, with predictions, after the results
that motivated it. The bidirectional comparison was pre-registered with its own confirmatory tests and run on the same
7 seeds. The reversible and Metropolis--Hastings runs used 3 seeds each and are summarized descriptively: the
reversible arm ran 60 rounds of recursive training, and the Metropolis--Hastings evaluation ran 100 attempted steps per
chain with the generator held fixed.

\section{Results}\label{sec:results}

\subsection{Anchored amplification preserves coverage; unanchored amplification collapses it}\label{sec:start}

Started from real positions, verified amplification kept the generator's coverage at its starting level: retention
1.010, about 1.0 in every game phase, against 0.643 for $G$ with gating alone (Table~\ref{tab:phase}; round-0 coverage was 0.939, against 0.971 for fresh real positions). The pre-registered
non-inferiority test against real-data replay supports it (difference $-0.000$ [$-0.007$, 0.005]), and it was more
novel than replay ($+0.048$ [0.030, 0.066]; descriptive, just below our 0.05 threshold of interest). Anchoring does the
coverage work: replay alone improved on $G$ by $+0.367$ [0.318, 0.420], and other sources derived from real data, a
frozen round-0 generator and a shuffled-input $T$, also held coverage (0.992 and 1.007). What the transition model
adds is that each new state is an exact, rule-verified extension of a real position, rather than a repeated position
or a board that only passes a plausibility check.

Started from the generator's own boards, the same amplifier failed. Our primary hypothesis, that it would preserve
coverage better than $G$ alone, is refuted: retention was 0.272 lower [$-0.346$, $-0.190$], in 7 of 7 seeds. By
per-sample measures it looked fine: realism passed its pre-registered non-inferiority condition (retention 1.017
against 0.904) and novelty rose ($+0.079$ [0.003, 0.178]). That realism rose in a collapsing arm also shows that
nearest-neighbour precision rewards concentration, so we do not treat it alone as evidence of quality.

\begin{figure}[t]
\centering
\includegraphics[width=\columnwidth]{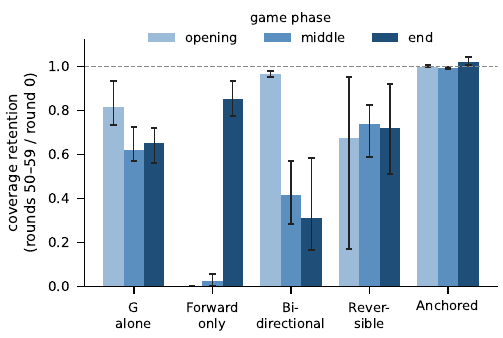}
\caption{Coverage retention by game phase for five ways of filling the amplified half of the pool, seeds 5--7 (bars:
mean; whiskers: seed range). Forward-only amplification keeps mainly the endgame; among the unanchored designs,
bidirectional amplification preserves the opening best, the reversible design reduces concentration on average, and
only anchored amplification keeps every phase at its starting level.}
\label{fig:phase}
\end{figure}

The phase breakdown shows what happened (Table~\ref{tab:phase}, Figure~\ref{fig:phase}). Coverage retention of
opening and middle-game positions fell to 0.000 and 0.026, while the end game kept 0.840. In a post hoc check, the
end-phase share of the generator's boards rose from 0.369 at round 0 to 0.999 in rounds 50--59, and after round 58
half of its samples were finished games, against 0.049 with anchoring. Random legal moves collapsed the same way
(end-phase share 1.000), so the failure does not come from bad transitions.

\begin{table}[t]
\centering
\small
\begin{tabular}{@{}lrrr@{}}
\toprule
Arm & Opening & Middle & End \\
\midrule
$G$ alone & 0.788 & 0.589 & 0.645 \\
$T$ on $G$'s boards & 0.000 & 0.026 & 0.840 \\
Random $T$ on $G$'s boards & 0.000 & 0.001 & 0.706 \\
$T$ on real states & 1.002 & 1.001 & 1.016 \\
Replay & 1.003 & 1.012 & 1.004 \\
\bottomrule
\end{tabular}
\caption{Coverage retention by game phase, rounds 50--59, mean over 7 seeds; descriptive.}
\label{tab:phase}
\end{table}

The planned interaction confirms that the effect of learned transitions on coverage depended on anchoring ($+0.272$
[0.188, 0.344], two-sided $p = 0.016$): they reduced coverage without real anchors ($-0.272$) and made no difference with
them ($-0.000$). In the control contrasts (C2), unanchored $T$ was more novel than frozen $G_0$ ($+0.122$
[0.085, 0.160]) and shuffled $T$ ($+0.136$ [0.126, 0.144]), but both contrasts failed their coverage condition and are
labelled inconclusive; because both controls carry real-data information (Section~\ref{sec:setup}), they cannot
separate learned from unlearned structure.

\subsection{Validity is not realism: learned move choice keeps chains realistic}\label{sec:validity}

Verified chains are valid by construction, but are they realistic? We ran chains of 1 to 20 steps from real positions
with three move sources (Table~\ref{tab:depth}). The cleanest comparison is between $T$'s move choice executed by the
engine and uniform random legal moves, since both survive almost every step: learned moves stayed realistic (0.973
after 3 steps, 0.953 after 20), while random legal moves drifted (0.911 and 0.484). Random chains reach new positions
faster, so at depth 3 they yield more realistic novel positions per start (0.846 against 0.722). When $T$ also predicts
the board itself, the gate stops 17\% of chains at the first step and 98\% by depth 20; those survivors are scored
against a reference reduced to their number, so we do not compare them across models. Because an accepted state equals
the engine's result, the realism of accepted chains comes from $T$'s choice of move, not from its board predictions.

\begin{table}[t]
\centering
\footnotesize
\setlength{\tabcolsep}{3pt}
\begin{tabular}{@{}rlrrrr@{}}
\toprule
Depth & Chain model & Survival & Realism & Novelty & Yield/start \\
\midrule
1 & $T$ & 0.830 & 0.985 & 0.442 & 0.358 \\
1 & $T$ policy + engine & 1.000 & 0.979 & 0.477 & 0.461 \\
1 & Random legal moves & 1.000 & 0.965 & 0.733 & 0.700 \\
\addlinespace
3 & $T$ & 0.579 & 0.984 & 0.631 & 0.357 \\
3 & $T$ policy + engine & 1.000 & 0.973 & 0.748 & 0.722 \\
3 & Random legal moves & 1.000 & 0.911 & 0.934 & 0.846 \\
\addlinespace
9 & $T$ & 0.203 & 0.994 & 0.708 & 0.143 \\
9 & $T$ policy + engine & 1.000 & 0.962 & 0.921 & 0.882 \\
9 & Random legal moves & 1.000 & 0.645 & 1.000 & 0.645 \\
\addlinespace
20 & $T$ & 0.019 & 0.995 & 0.962 & 0.019 \\
20 & $T$ policy + engine & 0.971 & 0.953 & 0.998 & 0.924 \\
20 & Random legal moves & 0.971 & 0.484 & 1.000 & 0.470 \\
\bottomrule
\end{tabular}
\caption{Chains of 1 to 20 steps from the same real positions, means over 7 seeds (2,000 starts per seed).
Yield/start: realistic-novel yield per start. $T$: $T$ predicts the move and the board, and the chain stops at the
first rejected step; realism and novelty are over surviving chains, scored against a reference reduced to the number
of survivors, so these rows are not directly comparable with the other two at depths with low survival. $T$ policy +
engine: $T$ chooses among legal moves and the engine applies them (post hoc). Random legal moves: the engine applies a
uniformly random legal move. Descriptive.}
\label{tab:depth}
\end{table}

Inside the recursive loop the evidence is weaker. In the predecessor study, amplifying real states with learned rather
than random moves kept the generator more realistic ($+0.111$, Holm-adjusted 98.3\% CI [0.086, 0.135], $p = 0.0025$,
supports); in the main study, with chains from the generator's own boards, the difference was $+0.034$ [$-0.000$,
0.062], labelled inconclusive.

$T$ has also learned the rules. Given the correct move, it produces the exact next board for 97.2\% of held-out
positions, 95.3\% of never-played positions, 96.4\% of positions transformed by the symmetries that preserve the
starting position, and 96.2\% of positions transformed by the others (descriptive; means over 7 seeds). Because WTHOR
stores every game opening with f5, the first group comes from first moves never seen in training, and the second from
mirrored games that start from a different initial arrangement. $T$ applies the rules but does not always follow them:
78--80\% of its own moves are legal. In the predecessor study, gates also shaped what a self-training $T$ retained: a
human-likeness gate kept 83\% of its human move-matching, against 29\% with no gate (Appendix~\ref{app:G}).

\subsection{A prompted foundation model as a transition engine}\label{sec:fm}

Given the rules and three worked examples, Qwen2.5-14B-Instruct \cite{qwen2024qwen25} produced the exact next board for
0.5\% of positions when told the move, against 96\% for $T$. Its own moves were legal 6.2\% of the time on fully parsed
answers, and at most 19--23\% even if every unparsed answer had contained a legal move, against 79\% for $T$ (500
positions per set; Appendix~\ref{app:F}). One model and one prompt support only a narrow reading: the foundation
model's priors did not supply exact transitions in this domain.

\subsection{Removing the forward push}\label{sec:followups}

If the collapse comes from transitions that only move forward, removing that push should help. Three follow-up runs
test this without real anchors; full results are in Appendices~\ref{app:A} and~\ref{app:H}.

\paragraph{Bidirectional.} A second model, trained on the same games read backward, proposes predecessors that the
engine verifies exactly, and each step goes forward or backward with probability 1/2. Over 7 seeds, the end-phase
share fell by 0.792 relative to forward-only amplification ([0.477, 0.987], Holm $p = 0.016$, supports), but coverage
retention did not improve on $G$ alone ($-0.147$ [$-0.350$, 0.014], refutes). In six of seven runs the generator
concentrated on the opening instead (opening share 0.53--0.99, post hoc; on one seed at round 59, 98\% of samples were
openings and 74\% exact training copies), and one run kept its end-phase concentration (0.926). Backward steps were
accepted less often than forward steps, so this was not a net backward flow; a post hoc reading is that backward
chains converge on the few positions near the start of a game, producing duplicates that the refit over-weights.

\paragraph{Reversible.} Learned policies choose only the action, the engine executes it in either direction, and a step
with no legal action stays in place, so no step is rejected. Over 60 recursive rounds and 3 seeds, coverage retention
was 0.722: above $G$ alone in every seed (by 0.058 on average) and above forward-only (0.374) and bidirectional
amplification (0.452), with almost no training copies, but well below anchored amplification on the same seeds
(1.007). Realism retention fell to the generator-alone level (0.874; supplementary), and one seed still drifted mostly
to the end phase (end share 0.72).

\paragraph{Metropolis--Hastings.} To remove the remaining drift exactly, each reversible proposal was accepted with the
Metropolis--Hastings probability for a target proportional to the frozen round-0 generator's likelihood, using exact
proposal probabilities; chains ran 100 attempted steps with the generator held fixed (3 seeds, 500 chains per start
set). From real positions and round-0 samples, the uncorrected walk drifted 2.56 and 2.65 discs forward and its realism
fell to 0.939 and 0.933, while the corrected walk kept realism at 0.988 and 0.985, did not drift from the round-0
samples ($+0.07$ discs) and moved 1.12 discs backward from real positions, toward the target's mean. From the end- and
opening-collapsed pools, it moved 1.38 and 0.64 discs toward the middle game, against 4.57 and 6.53 uncorrected,
accepting 23\% and 56\% of attempted steps, because the target rates those positions as realistic. The correction
stops the forward creep and protects realism, but recovers collapsed distributions only slowly, and it was not tested
inside the recursive loop. All eight recorded predictions for this run failed under their pre-specified reading rules,
several because the correction did better than predicted (Appendix~\ref{app:B}).

\section{Why unanchored amplification drifts (post hoc)}\label{sec:theory}

We give a short, conditional account of the drift and check it against the experiment (post hoc); full statements,
proofs and further checks are in Appendix~\ref{app:T}.

\paragraph{Setting.} Let $\phi$ be a board's disc count. Each round, the generator is refit on a pool
$\Pi_t = (1-\lambda)\,\hat G_t + \lambda\,A(\mu_t)$, where $\hat G_t$ is the law of its gated samples (mean disc count
$m_t$), $\lambda = 1/2$, and $A(\mu)$ is the law of the states contributed by chains started from $\mu$: the
generator's non-terminal samples (unanchored) or the seed positions $P$ (anchored). Every accepted move adds one disc
(a pass adds none). We assume the refit reproduces the pool's disc-count histogram up to total variation
$\eta_{\mathrm{fit}}$; measured on saved checkpoints, $\eta_{\mathrm{fit}}$ was 0.02 to 0.05.

\paragraph{Exact decomposition.} A chain contributes only if its first step is accepted, with probability $q$, so the
amplified share's mean disc count is $\mathbb{E}_A[\phi] = \mathbb{E}_\mu[\phi] + B(\mu) + \bar G(\mu) - \kappa(\mu)$:
a selection term $B(\mu) = \operatorname{Cov}_\mu(q,\phi)/\mathbb{E}_\mu[q]$ computed on non-terminal starts, the
acceptance-weighted chain gain $\bar G(\mu)$, between 1 and 3 for ordinary starts, and a correction $\kappa(\mu)$ for
discarding finished games as starts.

\paragraph{Proposition 1 (unanchored pools).} With starts from the generator, the pool's mean disc count exceeds the
generator's by exactly $\lambda(\bar G_t + B_t - \kappa_t)$, so every refit inherits a forward push unless selection
and refit losses cancel it; nothing in the argument depends on the transitions being learned. As a post hoc
reconstruction of the realized pools, the identity matched within 0.09 discs on every checked seed and round (for
learned $T$ after round 9, 0.686 predicted against 0.707 measured), while the generator's mean disc count climbed from
35.5 to 62.0 and half of its samples were finished games by round 58. The identity describes the push in each pool;
how much of it the refit passes on to the next generator varied by seed, so the theory accounts for the drift but does
not by itself certify it.

\paragraph{Proposition 2 (anchored pools).} With starts from $P$, the amplified share has the same law in every round,
so the generator's disc-count law contracts toward it by a factor of 1/2 per round in $W_1$ distance, up to refit and
sampling error: anchoring bounds the shift instead of letting it compound. The predicted offset of 1.71 discs above the
seed positions' mean compares with measured offsets of 1.99 to 2.36 (seed means), and a corollary bounds the
generator's early-phase mass from below (Appendix~\ref{app:T}); measured, the anchored generator kept 0.625 of its mass
below the end phase.

\paragraph{Scope.} These results concern disc-count marginals and rest on the measured refit assumption; they explain the
push behind the drift, not the loss of coverage within a phase. A kernel whose moves only add discs cannot leave $P$
invariant; Appendix~\ref{app:T} gives the condition (detailed balance with respect to $P$) under which a two-way kernel
would, which Section~\ref{sec:followups} tests.

\section{Discussion}\label{sec:discussion}

\paragraph{Why constructive amplification helps.} A generator with gates alone can only remove its own bad samples.
Rejection never adds back what the generator has stopped producing, so its losses compound: after 60 rounds it kept
0.64 of its coverage and 0.90 of its realism. Anchored amplification adds, every round, states that are valid by
construction and close to human play, because they are short, rule-verified extensions of real positions chosen by a
learned move policy. Each refit is pulled back toward the real distribution, and coverage and realism stay at their
starting levels. Replay provides the same pull, so anchoring does the coverage work; what the transition model adds is
that the pull comes with new, verified states rather than repeated ones. Started from generated states, the same
mechanism runs in reverse: the amplifier extends whatever the generator already produces, always forward in time, and
the gate cannot object, because every step is correct.

\paragraph{Monitoring.} Unanchored amplification kept realism non-inferior and raised novelty while eliminating whole
game phases, so per-sample quality scores and a step-level verifier would both have reported success. The unstratified
coverage endpoint detected the collapse; stratifying coverage by game phase explained it. Synthetic-data pipelines need
at least one distribution-level measure.

\paragraph{Beyond games (hypotheses).} Many verified operators used to build synthetic data move monotonically along
some variable: proofs and reasoning traces grow longer, programs grow larger, problems are made harder. Our results
suggest that amplifying a model's own outputs with such operators could ratchet a self-trained generator along that
variable while every step passes its verifier, and that anchoring amplification to real starting points would bound
the shift. Anchored constructive amplification may also help wherever real examples are scarce and exact validators
exist, such as code edits checked by compilers and tests or proof steps checked by proof assistants, provided it starts
from real states and is monitored with a distribution-level measure. We have tested none of this outside Othello.

\paragraph{Removing the anchor requirement.} The follow-ups show why this is hard: backward moves concentrated the
generator elsewhere, two-way execution reduced but did not remove the drift, and an exact correction stopped the creep
but recovered collapsed distributions slowly, because its target rates them as realistic. The most direct next tests
are the corrected amplifier inside the recursive loop, an anchored baseline with engine-executed uniform legal moves,
and causal tests of the mechanism, such as reducing the chain depth or reweighting amplified states by phase.

\paragraph{Limitations.} Our collapse results are for a regime that regenerates each round's training pool, half of it
amplified; an accumulating regime that keeps earlier pools \cite{gerstgrasser2024inevitable} would act as a partial
anchor. We study one game with small models and do not claim the effect sizes transfer. The C2 controls carry real-data
information, and we lack an anchored baseline with engine-executed uniform legal moves. Coverage is retention relative
to round 0; novelty means absence from the seed games, not usefulness, and we did not test downstream utility. The
foundation-model comparison uses one model and one prompt, and the drift mechanism is post hoc, checked against the
realized pools but not tested causally. The follow-up runs were designed after the main results. The reversible and
Metropolis--Hastings runs use 3 seeds and no confirmatory test; the latter held the generator fixed, was reduced from
2,000 to 500 chains per start set after a feasibility check and before any of its data, and excludes the 1.84\% of
seed positions whose side to move differs from the parity rule; the real start sets of both include seed-game
positions; and the bidirectional study's phase-balanced arm completed one of three seeds. In the chain-depth
experiment, $T$'s survivors are scored against a reduced reference. The main study's closed-loop and checkpoint
analyses were not completed within our compute budget, and the predecessor study used an earlier evaluation reference
and a different test.

\section{Conclusion}\label{sec:conclusion}

Subtractive verification can only reject; constructive verification can add. Started from real positions, a learned
transition model with exact step verification lets a recursively trained generator keep its full coverage, where
gating alone loses about a third of it, and adds rule-verified states that replay cannot. Started from the generator's
own outputs, the same verified transitions drift along the game's arrow of time and collapse coverage, a failure that
per-sample metrics and the verifier both miss, and removing the forward push is not enough on its own to undo it.
Exact verification guarantees that each step is correct; where amplification starts decides whether the distribution
survives.

\section*{Statements}

\paragraph{Pre-registration.} Each study's design, analysis code and predictions were frozen before its data were
collected, and the SHA-256 hash and dated commit of each freeze are recorded in the project repository (available on
request); the paper labels which analyses were confirmatory and which exploratory. An earlier research plan for this
program is registered on OSF (\url{https://osf.io/k6ez8/}, registered 10 November 2026). The
three follow-up runs were registered as dated amendments after the results that motivated them; for the
Metropolis--Hastings run, the reading rules and run code were frozen before the run, and the cross-seed scoring script
was written afterwards, before the results were downloaded. One planned machine assignment changed (a seed moved
between L4 machines); it is recorded in the session log and in the amendment's status record. Several predictions failed, including the main study's primary
prediction, the bidirectional study's coverage hypothesis and all eight predictions for the Metropolis--Hastings run.
Predictions for the main study and the follow-ups are listed in Appendix~\ref{app:B}.

\paragraph{AI use.} The authors designed the study, wrote the codebase, generated the initial predictions, and conducted all experiments. Under the authors’ supervision, Anthropic AI assistants were used during manuscript revision and to audit
mathematical proofs and numerical results, while OpenAI
Codex served as an independent reviewer of the code and
text. Additionally, an AI assistant generated and applied the
scoring rules for follow-up predictions. No AI system is cited
as a source, and the authors take full responsibility for the
drafting process and final content.

\paragraph{Reproducibility.} Code, configurations, per-round logs and the analysis reports will be released; WTHOR data
remains under its own licence.

\paragraph{Author contributions (CRediT).} A.K.: conceptualization, methodology, software, validation, formal analysis,
investigation, resources, data curation, writing (original draft; review \& editing), visualization, project
administration. S.L., T.S.M., S.M.G.: software (supporting; gate prototype implementations). S.G.: supervision;
resources, writing (review \& editing) and project administration (supporting).

\section*{Acknowledgments}
We thank Kevin Zhu and the Algoverse AI Research program for support and compute (NVIDIA L4 and A100 time), and the
NeSy-FM reviewer for suggesting a matched uniform-move comparison and a downstream utility test.

\bibliography{references}

\begin{thebibliography}{24}
\providecommand{\natexlab}[1]{#1}

\bibitem[{Alemohammad et~al.(2024)Alemohammad, Casco-Rodriguez, Luzi, Humayun, Babaei, LeJeune, Siahkoohi, and Baraniuk}]{alemohammad2024mad}
Alemohammad, S.; Casco-Rodriguez, J.; Luzi, L.; Humayun, A.~I.; Babaei, H.; LeJeune, D.; Siahkoohi, A.; and Baraniuk, R.~G. 2024.
\newblock Self-Consuming Generative Models Go {MAD}.
\newblock In \emph{International Conference on Learning Representations (ICLR)}.

\bibitem[{Bengio et~al.(2013)Bengio, Yao, Alain, and Vincent}]{bengio2013dae}
Bengio, Y.; Yao, L.; Alain, G.; and Vincent, P. 2013.
\newblock Generalized Denoising Auto-Encoders as Generative Models.
\newblock In \emph{Advances in Neural Information Processing Systems (NeurIPS)}.

\bibitem[{Bertrand et~al.(2024)Bertrand, Bose, Duplessis, Jiralerspong, and Gidel}]{bertrand2024stability}
Bertrand, Q.; Bose, A.~J.; Duplessis, A.; Jiralerspong, M.; and Gidel, G. 2024.
\newblock On the Stability of Iterative Retraining of Generative Models on their own Data.
\newblock In \emph{International Conference on Learning Representations (ICLR)}.

\bibitem[{B{\"o}hme, Pham, and Roychoudhury(2016)}]{boehme2016fuzzing}
B{\"o}hme, M.; Pham, V.-T.; and Roychoudhury, A. 2016.
\newblock Coverage-based Greybox Fuzzing as {M}arkov Chain.
\newblock In \emph{Proceedings of the ACM SIGSAC Conference on Computer and Communications Security (CCS)}, 1032--1043.

\bibitem[{Dey and Donoho(2024)}]{dey2024universality}
Dey, A.; and Donoho, D. 2024.
\newblock Universality of the $\pi^2/6$ Pathway in Avoiding Model Collapse.
\newblock \emph{arXiv preprint arXiv:2410.22812}.

\bibitem[{Dohmatob et~al.(2024)Dohmatob, Feng, Yang, Charton, and Kempe}]{dohmatob2024tale}
Dohmatob, E.; Feng, Y.; Yang, P.; Charton, F.; and Kempe, J. 2024.
\newblock A Tale of Tails: Model Collapse as a Change of Scaling Laws.
\newblock In \emph{International Conference on Machine Learning (ICML)}, volume 235 of \emph{PMLR}, 11165--11197.

\bibitem[{{F{\'e}d{\'e}ration Fran{\c{c}}aise d'Othello}(2024)}]{wthor}
{F{\'e}d{\'e}ration Fran{\c{c}}aise d'Othello}. 2024.
\newblock {WTHOR} database of Othello games.
\newblock \url{https://www.ffothello.org/informatique/la-base-wthor/}.
\newblock Games 2018--2024.

\bibitem[{Feng et~al.(2025)Feng, Dohmatob, Yang, Charton, and Kempe}]{feng2025verification}
Feng, Y.; Dohmatob, E.; Yang, P.; Charton, F.; and Kempe, J. 2025.
\newblock Beyond Model Collapse: Scaling Up with Synthesized Data Requires Verification.
\newblock In \emph{International Conference on Learning Representations (ICLR)}.
\newblock ArXiv:2406.07515.

\bibitem[{Gerstgrasser et~al.(2024)Gerstgrasser, Schaeffer, Dey, Rafailov, Sleight, Hughes, Korbak, Agrawal, Pai, Gromov, Roberts, Yang, Donoho, and Koyejo}]{gerstgrasser2024inevitable}
Gerstgrasser, M.; Schaeffer, R.; Dey, A.; Rafailov, R.; Sleight, H.; Hughes, J.; Korbak, T.; Agrawal, R.; Pai, D.; Gromov, A.; Roberts, D.~A.; Yang, D.; Donoho, D.~L.; and Koyejo, S. 2024.
\newblock Is Model Collapse Inevitable? Breaking the Curse of Recursion by Accumulating Real and Synthetic Data.
\newblock \emph{arXiv preprint arXiv:2404.01413}.

\bibitem[{Gillman et~al.(2024)Gillman, Freeman, Aggarwal, Hsu, Luo, Tian, and Sun}]{gillman2024selfcorrecting}
Gillman, N.; Freeman, M.; Aggarwal, D.; Hsu, C.-H.; Luo, C.; Tian, Y.; and Sun, C. 2024.
\newblock Self-Correcting Self-Consuming Loops for Generative Model Training.
\newblock In \emph{International Conference on Machine Learning (ICML)}, volume 235 of \emph{PMLR}, 15646--15677.

\bibitem[{Janner et~al.(2019)Janner, Fu, Zhang, and Levine}]{janner2019mbpo}
Janner, M.; Fu, J.; Zhang, M.; and Levine, S. 2019.
\newblock When to Trust Your Model: Model-Based Policy Optimization.
\newblock In \emph{Advances in Neural Information Processing Systems (NeurIPS)}.

\bibitem[{Kazdan et~al.(2025)Kazdan, Schaeffer, Dey, Gerstgrasser, Rafailov, Donoho, and Koyejo}]{kazdan2025thrive}
Kazdan, J.; Schaeffer, R.; Dey, A.; Gerstgrasser, M.; Rafailov, R.; Donoho, D.~L.; and Koyejo, S. 2025.
\newblock Collapse or Thrive: Perils and Promises of Synthetic Data in a Self-Generating World.
\newblock In \emph{International Conference on Machine Learning (ICML)}, volume 267 of \emph{PMLR}, 29469--29494.

\bibitem[{Kynk{\"a}{\"a}nniemi et~al.(2019)Kynk{\"a}{\"a}nniemi, Karras, Laine, Lehtinen, and Aila}]{kynkaanniemi2019precision}
Kynk{\"a}{\"a}nniemi, T.; Karras, T.; Laine, S.; Lehtinen, J.; and Aila, T. 2019.
\newblock Improved Precision and Recall Metric for Assessing Generative Models.
\newblock In \emph{Advances in Neural Information Processing Systems (NeurIPS)}.

\bibitem[{Lai et~al.(2020)Lai, Shen, Zhang, and Yu}]{lai2020bmpo}
Lai, H.; Shen, J.; Zhang, W.; and Yu, Y. 2020.
\newblock Bidirectional Model-based Policy Optimization.
\newblock In \emph{International Conference on Machine Learning (ICML)}, volume 119 of \emph{PMLR}, 5618--5627.

\bibitem[{Li et~al.(2023)Li, Hopkins, Bau, Vi{\'e}gas, Pfister, and Wattenberg}]{li2023othello}
Li, K.; Hopkins, A.~K.; Bau, D.; Vi{\'e}gas, F.; Pfister, H.; and Wattenberg, M. 2023.
\newblock Emergent World Representations: Exploring a Sequence Model Trained on a Synthetic Task.
\newblock In \emph{International Conference on Learning Representations (ICLR)}.

\bibitem[{Naeem et~al.(2020)Naeem, Oh, Uh, Choi, and Yoo}]{naeem2020coverage}
Naeem, M.~F.; Oh, S.~J.; Uh, Y.; Choi, Y.; and Yoo, J. 2020.
\newblock Reliable Fidelity and Diversity Metrics for Generative Models.
\newblock In \emph{International Conference on Machine Learning (ICML)}, volume 119 of \emph{PMLR}, 7176--7185.

\bibitem[{Nanda, Lee, and Wattenberg(2023)}]{nanda2023linear}
Nanda, N.; Lee, A.; and Wattenberg, M. 2023.
\newblock Emergent Linear Representations in World Models of Self-Supervised Sequence Models.
\newblock In \emph{Proceedings of the 6th BlackboxNLP Workshop}, 16--30.

\bibitem[{{Qwen Team}(2024)}]{qwen2024qwen25}
{Qwen Team}. 2024.
\newblock Qwen2.5 Technical Report.
\newblock \emph{arXiv preprint arXiv:2412.15115}.

\bibitem[{Shumailov et~al.(2024)Shumailov, Shumaylov, Zhao, Papernot, Anderson, and Gal}]{shumailov2024collapse}
Shumailov, I.; Shumaylov, Z.; Zhao, Y.; Papernot, N.; Anderson, R.; and Gal, Y. 2024.
\newblock {AI} models collapse when trained on recursively generated data.
\newblock \emph{Nature}, 631(8022): 755--759.

\bibitem[{Silver et~al.(2018)Silver, Hubert, Schrittwieser, Antonoglou, Lai, Guez, Lanctot, Sifre, Kumaran, Graepel, Lillicrap, Simonyan, and Hassabis}]{silver2018alphazero}
Silver, D.; Hubert, T.; Schrittwieser, J.; Antonoglou, I.; Lai, M.; Guez, A.; Lanctot, M.; Sifre, L.; Kumaran, D.; Graepel, T.; Lillicrap, T.; Simonyan, K.; and Hassabis, D. 2018.
\newblock A general reinforcement learning algorithm that masters chess, shogi, and {Go} through self-play.
\newblock \emph{Science}, 362(6419): 1140--1144.

\bibitem[{Trinh et~al.(2024)Trinh, Wu, Le, He, and Luong}]{trinh2024alphageometry}
Trinh, T.~H.; Wu, Y.; Le, Q.~V.; He, H.; and Luong, T. 2024.
\newblock Solving olympiad geometry without human demonstrations.
\newblock \emph{Nature}, 625(7995): 476--482.

\bibitem[{Vafa et~al.(2024)Vafa, Chen, Rambachan, Kleinberg, and Mullainathan}]{vafa2024worldmodel}
Vafa, K.; Chen, J.~Y.; Rambachan, A.; Kleinberg, J.; and Mullainathan, S. 2024.
\newblock Evaluating the World Model Implicit in a Generative Model.
\newblock In \emph{Advances in Neural Information Processing Systems (NeurIPS)}.

\bibitem[{Yi et~al.(2026)Yi, Liu, Cheng, and Xu}]{yi2026escaping}
Yi, B.; Liu, Q.; Cheng, Y.; and Xu, H. 2026.
\newblock Escaping Model Collapse via Synthetic Data Verification: Near-term Improvements and Long-term Convergence.
\newblock In \emph{International Conference on Learning Representations (ICLR)}.

\bibitem[{Zhu et~al.(2025)Zhu, Cheng, Li, Zhang, Hua, Lv, Ding, Lin, Zheng, and Zhou}]{zhu2025toedit}
Zhu, X.; Cheng, D.; Li, H.; Zhang, K.; Hua, E.; Lv, X.; Ding, N.; Lin, Z.; Zheng, Z.; and Zhou, B. 2025.
\newblock How to Synthesize Text Data without Model Collapse?
\newblock In \emph{International Conference on Machine Learning (ICML)}, volume 267 of \emph{PMLR}, 79746--79771.

\end{thebibliography}

\appendix

\providecommand{\nosrc}[1]{\textbf{[not available]}}
\providecommand{\lab}[1]{\textsc{#1}}
\providecommand{\rs}[1]{[R#1]}
\providecommand{\status}[1]{\textup{[\emph{#1}]}}
\providecommand{\Gz}{\ensuremath{G_0}}
\providecommand{\EE}{\mathbb{E}}
\providecommand{\PP}{\mathbb{P}}
\providecommand{\TV}{\operatorname{TV}}
\providecommand{\Law}{\operatorname{Law}}
\providecommand{\one}{\mathbf{1}}

\makeatletter
\@ifundefined{lemma}{\newtheorem{lemma}{Lemma}}{}
\@ifundefined{proposition}{\newtheorem{proposition}{Proposition}}{}
\@ifundefined{corollary}{\newtheorem{corollary}{Corollary}}{}
\@ifundefined{conjecture}{\newtheorem{conjecture}{Conjecture}}{}
\@ifundefined{definition}{\theoremstyle{definition}\newtheorem{definition}{Definition}}{}
\@ifundefined{assumption}{\theoremstyle{definition}\newtheorem{assumption}{Assumption}}{}
\@ifundefined{remark}{\theoremstyle{remark}\newtheorem{remark}{Remark}}{}
\theoremstyle{plain}
\makeatother

\section{Official results}\label{app:A}

This appendix lists every pre-registered contrast of the main study and of the bidirectional extension with the label
that the frozen analysis assigned to it. Each table gives the status of every number (\lab{official} = decided by the
frozen pre-registered analysis; \lab{descriptive} = pre-registered as a descriptive view, no test and no label).
Everything here was produced by the analysis code frozen with the main study's pre-registration (frozen and hashed on
2026-11-13) and with the bidirectional extension's amendment (frozen and hashed on 2026-11-20).

\subsection{Test, intervals and decision rules}\label{app:A-rules}

\paragraph{Endpoint.} For every metric (coverage, realism, novelty) and every contrast, the endpoint is the retention
averaged over rounds 50--59: the mean over those rounds of the metric divided by its round-0 value, per run, for the
generator's samples against the fixed held-out reference.

\paragraph{Test.} Each contrast is a one-sided exact paired sign-flip (Fisher--Pitman) permutation test on the
per-seed differences between two arms of the same seed (the arms of a seed share their round-0 fits, so they form a
matched set). The smallest effect size of interest (SESOI) is 0.05 and $\alpha = 0.05$. Every two-sided 95\% interval
is obtained by inverting the exact paired sign-flip test (the set of shifts that the two one-sided exact tests do not
reject at 0.025 each), not by a bootstrap. As a sensitivity analysis, the exact unpaired permutation test is run on the
same seed-pairs, with its own Holm correction.

\paragraph{Non-inferiority.} Every non-inferiority co-condition, and the coverage part of C1b, is a one-sided exact
test at 0.05 with margin 0.05: the paired sign-flip test of (difference $+\,0.05) > 0$ must give $p \le 0.05$, that is,
the one-sided 95\% lower bound of the difference must be $> -0.05$.

\paragraph{Families.} The primary claim C1a is a family of one ($m = 1$, tested at 0.05). C2 (C2a, C2b) is a separate
confirmatory family with Holm correction ($m = 2$, $\alpha = 0.05$). There is no correction across C1 and C2 (disclosed
in the pre-registration). C1b is a labelled secondary; the planned interaction is unadjusted and two-sided; all other
labelled contrasts are unadjusted secondaries with their own labels.

\paragraph{Labels.} A label needs at least 6 complete seed-pairs (otherwise \emph{incomplete}); the label on all 7
pairs is final. \emph{Refutes}: the upper bound of the 95\% interval is below the SESOI (direction ``contrary'' if
below 0). \emph{Supports}: the Holm-adjusted $p \le 0.05$, the mean difference $\ge$ SESOI and every co-condition holds.
Otherwise \emph{inconclusive}, written ``inconclusive (co-condition failed)'' when only a co-condition failed. C1b's
label rests on coverage non-inferiority alone: supports (non-inferior), refutes (95\% upper bound $< -0.05$,
``inferior'') or inconclusive; its novelty part is descriptive (estimate and exact 95\% interval, no test, no label).
The interaction is labelled \emph{positive} (the transition effect is larger with real anchors) if the two-sided
$p \le 0.05$ and the interval's lower bound is above 0, \emph{negative} if $p \le 0.05$ and the upper bound is below 0,
and otherwise \emph{no interaction detected}.

\paragraph{Completeness.} All seven arms (G alone, T on G's boards, T on real states, Replay, Frozen $G_0$, Random T,
Shuffled T) were complete for all seven pre-registered seeds (5--11), so every contrast below uses 7 of 7 seed-pairs
and every label is final (\lab{official}).

\subsection{Main study: pre-registered contrasts}\label{app:A-main}

\begin{table*}[t]
\centering
\footnotesize
\setlength{\tabcolsep}{3pt}
\caption{Pre-registered contrasts of the main study (7 of 7 seed-pairs each; endpoint: retention, rounds 50--59).
Estimate = mean per-seed difference (first arm minus second); 95\% CI by inverting the exact paired sign-flip test;
$p$ one-sided, except in the interaction rows (two-sided); for the C1b coverage part, $p$ is the non-inferiority
$p$. NI = non-inferiority. The C1b novelty part is descriptive by pre-registration: it has no
test and no label. Co-conditions and the unpaired sensitivity analysis are in Table~\ref{tab:A-co}.}
\label{tab:A-main}
\begin{tabular}{p{1.4in}lp{0.95in}rlllp{1.05in}}
\toprule
Contrast & Metric & Family; status & Estimate & 95\% CI & $p$ & Holm $p$ & Outcome (pre-registered label) \\
\midrule
C1a: T on G's boards vs G alone & coverage & C1 (primary, $m = 1$); \lab{official} & $-$0.272 & [$-$0.346, $-$0.190] & 1.0000 & 1.0000 & refutes \\ %
C2a: T on G's boards vs Frozen $G_0$ & novelty & C2 (Holm $m = 2$); \lab{official} & 0.122 & [0.085, 0.160] & 0.0078 & 0.0156 & inconclusive (co-condition failed) \\ %
C2b: T on G's boards vs Shuffled T & novelty & C2 (Holm $m = 2$); \lab{official} & 0.136 & [0.126, 0.144] & 0.0078 & 0.0156 & inconclusive (co-condition failed) \\ %
\addlinespace
C1b: T on real states vs Replay, coverage part & coverage & labelled secondary, unadjusted; \lab{official} & $-$0.000 & [$-$0.007, 0.005] & 0.0078 & -- & non-inferior; C1b label: supports \\ %
C1b: T on real states vs Replay, novelty part & novelty & pre-registered as descriptive; \lab{descriptive} & 0.048 & [0.030, 0.066] & -- & -- & no test, no label \\ %
\addlinespace
Interaction: (T on real states $-$ Replay) $-$ (T on G's boards $-$ G alone) & coverage & planned, unadjusted, two-sided; \lab{official} & 0.272 & [0.188, 0.344] & 0.0156 & -- & positive (the transition effect is larger with real anchors) \\ %
Interaction (same contrast) & novelty & planned interaction on novelty: secondary; \lab{official} & $-$0.031 & [$-$0.132, 0.032] & 0.5469 & -- & no interaction detected \\ %
\bottomrule
\end{tabular}
\end{table*}

\begin{table*}[t]
\centering
\footnotesize
\setlength{\tabcolsep}{3pt}
\caption{Co-conditions and the unpaired sensitivity analysis of the main study's confirmatory contrasts
(\lab{official}). A non-inferiority (NI) co-condition holds (``ok'') when the one-sided 95\% lower bound of the
difference is above $-0.05$ (margin 0.05, one-sided exact test at 0.05). For C1b the source reports the unpaired
non-inferiority $p$ only (no separate unpaired label).}
\label{tab:A-co}
\begin{tabular}{p{1.1in}lrllp{0.9in}p{1.5in}}
\toprule
Contrast & Co-condition & Lower bound & $p$ & Result & Unpaired $p$ & Unpaired label \\
\midrule
C1a & realism NI & 0.058 & 0.0078 & ok & 1.0000 (Holm) & refutes \\ %
\addlinespace
C2a & realism NI & 0.008 & 0.0078 & ok & \multirow{2}{0.9in}{0.0006 (Holm)} & \multirow{2}{1.5in}{inconclusive (co-condition failed)} \\ %
 & coverage NI & $-$0.648 & 1.0000 & FAIL & & \\ %
\addlinespace
C2b & realism NI & $-$0.001 & 0.0078 & ok & \multirow{2}{0.9in}{0.0006 (Holm)} & \multirow{2}{1.5in}{inconclusive (co-condition failed)} \\ %
 & coverage NI & $-$0.665 & 1.0000 & FAIL & & \\ %
\addlinespace
C1b (coverage NI is the contrast itself) & -- & -- & -- & -- & 0.0003 (NI, unadjusted) & -- \\ %
\bottomrule
\end{tabular}
\end{table*}

\paragraph{Reading.} C1a, the primary claim, is refuted: amplifying the generator's own boards with learned
transitions lowered coverage retention relative to G alone, although its realism co-condition held. C2a and C2b had
positive novelty differences with Holm $p = 0.0156$ but are labelled inconclusive because their coverage
non-inferiority co-conditions failed. C1b supports coverage non-inferiority of T on real states to Replay; its
novelty part is descriptive (the separate novelty secondary on the same contrast is labelled inconclusive,
Table~\ref{tab:A-sec}). The interaction on coverage is positive.%

\subsection{Main study: secondary contrasts}\label{app:A-secondary}

\begin{table*}[t]
\centering
\footnotesize
\setlength{\tabcolsep}{3pt}
\caption{Secondary contrasts of the main study (\lab{official}; secondary, unadjusted, each with its own label;
endpoint: retention, rounds 50--59; one-sided $p$; 95\% CI by inverting the exact paired sign-flip test). The learned
vs random contrast is a conceptual, not a direct, replication of the predecessor study's H4: here the random
chains start from the generator's gated boards, in the predecessor study from real anchors. The pooled rows combine the
predecessor study's 3 seeds with the main study's 7; the predecessor's seeds were evaluated against the predecessor's
reference, which overlapped the seed games, so the pool mixes the two studies' evaluation references.}
\label{tab:A-sec}
\begin{tabular}{p{2.5in}llrlll}
\toprule
Contrast & Metric & Pairs & Estimate & 95\% CI & $p$ & Label \\
\midrule
\multicolumn{7}{l}{\emph{Anchor effects}} \\
Replay vs G alone (anchor effect without transition) & coverage & 7 of 7 & 0.367 & [0.318, 0.420] & 0.0078 & supports \\ %
T on real states vs T on G's boards (anchor effect with transition) & coverage & 7 of 7 & 0.639 & [0.604, 0.671] & 0.0078 & supports \\ %
\addlinespace
\multicolumn{7}{l}{\emph{Learned vs random transitions (realism)}} \\
T on G's boards vs Random T & realism & 7 of 7 & 0.034 & [$-$0.000, 0.062] & 0.0312 & inconclusive \\ %
\addlinespace
\multicolumn{7}{l}{\emph{Novelty for every factorial contrast}} \\
C1a contrast: T on G's boards vs G alone & novelty & 7 of 7 & 0.079 & [0.003, 0.178] & 0.0078 & supports \\ %
C1b contrast: T on real states vs Replay & novelty & 7 of 7 & 0.048 & [0.030, 0.066] & 0.0078 & inconclusive \\ %
Replay vs G alone & novelty & 7 of 7 & $-$0.121 & [$-$0.189, $-$0.021] & 0.9922 & refutes \\ %
T on real states vs T on G's boards & novelty & 7 of 7 & $-$0.151 & [$-$0.158, $-$0.144] & 1.0000 & refutes \\ %
\addlinespace
\multicolumn{7}{l}{\emph{Pooled predecessor study + main study (the pool mixes two evaluation references)}} \\
T on real states vs Replay & coverage & 10 of 10 & $-$0.011 & [$-$0.025, 0.002] & 0.9424 & refutes \\ %
T on real states vs G alone & coverage & 10 of 10 & 0.361 & [0.326, 0.399] & 0.0010 & supports \\ %
\bottomrule
\end{tabular}
\end{table*}

Two secondary rows share their numbers with Table~\ref{tab:A-main}: the C1b novelty difference (0.048 [0.030, 0.066])
appears there as C1b's descriptive novelty part and here as the pre-registered novelty secondary, which has a test and
is labelled inconclusive.%

\subsection{Main study: validity checks}\label{app:A-validity}

\paragraph{Shuffled-T input independence.} The pre-registered check of Shuffled T (round 0, before the recursive
runs; fixed threshold 0.05 on the mean total-variation distance of the move and next-board distributions, 65000 of
65000 starts checked per seed) passed in every seed: per-seed mean TV was 0.0021--0.0033 for moves and 0.0028--0.0046
for next boards. The control is valid and no seed failed, so no seed was excluded from C2b and family C2 kept $m = 2$
(\lab{official}, validity check).

\paragraph{Degenerate runs.} None (\lab{official}). No run was marked degenerate (an arm whose own share accepts zero
boards for 3 consecutive rounds would have continued generator-only and been analysed as it ran), and no run had a
shortfall round.

\paragraph{Hardware.} Every seed ran all of its arms on one GPU type, an NVIDIA L4 (\lab{descriptive}); see
Appendix~\ref{app:I}.

\subsection{Bidirectional extension: pre-registered contrasts}\label{app:A-bidir}

The bidirectional extension adds Bidirectional T (each chain step backward with probability 1/2, otherwise forward,
starting from the generator's gated boards) and compares it with the main study's runs of the same seeds (same round-0
models, data, reference and settings, same GPU type; a different session and date, disclosed in its amendment). Window,
test, intervals, SESOI and label rules are those of the main study; a label needs at least 6 complete seed-pairs. The
confirmatory family has two hypotheses with Holm correction ($m = 2$, $\alpha = 0.05$): \emph{H-dir}, Bidirectional
T's generator ends with a lower end-phase share than T on G's boards (endpoint: mean over rounds 50--59 of the share of
the generator's evaluation sample in the end stratum); and \emph{H-dist}, Bidirectional T retains more coverage than
G alone, with realism non-inferiority as co-condition (as C1a). Two secondaries are labelled separately and
unadjusted: \emph{S-NI}, coverage retention of Bidirectional T non-inferior to T on real states (margin 0.05; labels
non-inferior / inferior / not shown); and \emph{S-disc}, the mean disc count of the generator half of the round-59
pool, T on G's boards minus Bidirectional T (one-sided exact test at 0.05, no SESOI in discs; labels ``lower mean disc
count'' / not shown).

\begin{table*}[t]
\centering
\footnotesize
\setlength{\tabcolsep}{3pt}
\caption{Pre-registered contrasts of the bidirectional extension (\lab{official}; 7 of 7 seed-pairs each). Estimate =
mean per-seed difference as written in the first column; 95\% CI by inverting the exact paired sign-flip test;
one-sided $p$ (for S-NI the non-inferiority $p$). NI = non-inferiority. The H-dist realism co-condition is shown as its one-sided 95\% lower
bound.}
\label{tab:A-bidir}
\begin{tabular}{p{1.6in}p{0.75in}rlllp{0.85in}p{0.75in}}
\toprule
Contrast (difference) & Family & Estimate & 95\% CI & $p$ & Holm $p$ & Co-condition & Label \\
\midrule
H-dir: end-phase share, T on G's boards $-$ Bidirectional T & confirmatory, Holm $m = 2$ & 0.792 & [0.477, 0.987] & 0.0078 & 0.0156 & -- & supports \\ %
H-dist: coverage retention, Bidirectional T $-$ G alone & confirmatory, Holm $m = 2$ & $-$0.147 & [$-$0.350, 0.014] & 0.9531 & 0.9531 & realism NI lower bound 0.039, ok & refutes \\ %
\addlinespace
S-NI: coverage retention, Bidirectional T $-$ T on real states (NI, margin 0.05) & secondary, unadjusted & $-$0.514 & [$-$0.686, $-$0.325] & 1.0000 & -- & -- & inferior \\ %
S-disc: final-round generator-pool mean disc count, T on G's boards $-$ Bidirectional T & secondary, unadjusted & 43.710 & [27.547, 52.897] & 0.0078 & -- & -- & lower mean disc count \\ %
\bottomrule
\end{tabular}
\end{table*}

The source does not print a $p$-value for the H-dist realism co-condition: \nosrc{p-value of the H-dist realism
non-inferiority co-condition}.

\paragraph{Merge and hardware checks.} The analysis found all 10 planned runs of the extension, with no duplicates,
no missing and no unplanned runs; all seven Bidirectional T runs were complete (\lab{official}, merge check). Every
round of every run ran on an NVIDIA L4 (\lab{official}, validity check). The exploratory, distribution-informed arm
Phase-balanced T, which enters no contrast, was complete for seed 5 only (seed 6 unfinished at round 21 of 59, seed 7
at round 0 of 59).%

\paragraph{Reading.} H-dir supports: Bidirectional T's generator ended with a lower end-phase share than that of
T on G's boards. H-dist refutes:
Bidirectional T did not retain more coverage than G alone (its realism co-condition held). Bidirectional T was
inferior to T on real states in coverage (S-NI) and had a lower final-round mean disc count than T on G's boards
(S-disc).%

\subsection{Pooled predecessor and main study}\label{app:A-pooled}

The main study's pre-registration lists one pooled secondary analysis: the arms that both studies ran (G alone,
T on real states, Replay), with the predecessor study's 3 seeds (0--2) added to the main study's 7, for 10 seed-pairs.
The pooled contrasts are \lab{official} secondaries and are reported with the pre-registered caveat that the two
studies used different evaluation references: the predecessor's reference was drawn at random from the test split, and
22.45\% of its positions were seed positions, which could favour the arms that inject real seed states (Replay, T on
real states); the main study's reference contains no seed or chain-anchor position. On the pool, T on real states vs
Replay on coverage retention is $-$0.011 [$-$0.025, 0.002], $p = 0.9424$, labelled \emph{refutes}; T on real states
vs G alone is 0.361 [0.326, 0.399], $p = 0.0010$, labelled \emph{supports} (Table~\ref{tab:A-sec}). The pooled
comparison with Replay is tested and labelled like the other secondaries (one-sided test of a positive difference,
SESOI 0.05), unlike C1b, which tests non-inferiority on the main study's seeds alone.
\section{Predictions and Outcomes}\label{app:B}

Before each study, the authors wrote dated predictions, frozen and hashed with its pre-registration or amendment
before any run or computation they concern. Quoted text is verbatim; other prediction text paraphrases the frozen
wording, keeping direction, thresholds and confidence (given as written). Internal study names are replaced by the
paper's arm names. Outcomes and labels come from the frozen analyses; the follow-ups' scores were recorded by the AI
coding assistant under reading rules fixed beforehand, and decide nothing.

\subsection{Main study}\label{app:B-main}

Eleven predictions, dated 2026-11-12 (before any run; formatted with AI assistance), frozen on 2026-11-13.
Confidence is the authors' probability that the pre-registered label (or stated pattern) comes out as predicted.
There is no scoring file (Table~\ref{tab:B-main}).

\begin{table*}[t]
\centering
\footnotesize
\setlength{\tabcolsep}{3pt}
\caption{Main study. Intervals: 95\% exact intervals of the mean per-seed difference (7 seeds). Last column: the
official label (or check) that directly decides the prediction; ``---'' otherwise. No correct/incorrect judgment.}
\label{tab:B-main}
\begin{tabular}{p{2.0in}p{0.5in}p{3.4in}p{0.85in}}
\toprule
Prediction (paraphrase unless quoted) & Conf. & Outcome as recorded & Deciding label \\
\midrule
C1a: T on G's boards beats G alone on coverage, realism within the 0.05 non-inferiority margin & 85\% &
\lab{official}: \emph{refutes}; mean $-$0.272, [$-$0.346, $-$0.190], Holm $p$ 1.0000; realism co-condition met & refutes \\
C1b: T on real states non-inferior to Replay on coverage within 0.05; Replay may keep a small advantage & 65\% &
\lab{official}: \emph{supports}; mean $-$0.000, [$-$0.007, 0.005]. Novelty \lab{descriptive}: 0.048, [0.030, 0.066] & supports \\
Interaction: T's coverage benefit larger on G's boards than on real positions (label negative) & 70\% &
\lab{official}: \emph{positive}; mean 0.272, [0.188, 0.344], two-sided $p$ 0.0156 & positive \\
C2a: T on G's boards modestly more novel than Frozen $G_0$, non-inferior on realism and coverage & 55\% &
\lab{official}: \emph{inconclusive (co-condition failed)}; mean 0.122, [0.085, 0.160]; coverage co-condition failed & inconclusive \\
C2b: T on G's boards more novel than Shuffled T, realism and coverage maintained & 65\% &
\lab{official}: \emph{inconclusive (co-condition failed)}; mean 0.136, [0.126, 0.144]; coverage co-condition failed & inconclusive \\
Learned vs dumb: T on G's boards more realistic than Random T & 90\% &
\lab{official} (secondary): \emph{inconclusive}; mean 0.034, [$-$0.000, 0.062] & inconclusive \\
E1: exact next board (true move) ranks held-out, start-preserving symmetry, other symmetry, never-played; true move
5--15 points above own move; legality relatively high & 45\% &
\lab{descriptive}, same order. True move 0.972, 0.964, 0.962, 0.953; own move 0.774, 0.753, 0.748, 0.763; legality
0.802, 0.785, 0.778, 0.801 & --- \\
E3: survival falls with depth, novelty rises, realistic-novel yield peaks near depth 3; branching returns diminish
near 8 branches per board, more at 16 & 80\%; branching 35\% &
\lab{descriptive}, depths 1 / 3 / 9 / 15 / 20: survival 0.830 / 0.579 / 0.203 / 0.060 / 0.019; yield 0.358 / 0.357 /
0.143 / 0.052 / 0.019; novelty 0.442 / 0.631 / 0.708 / 0.871 / 0.962. Branching: \nosrc{E3 branching sweep} & --- \\
Closed loop: self-trained T keeps partial protection over G alone but is worse than frozen T long-run; its E1
accuracy rises, then plateaus and possibly declines & 65\% &
\lab{exploratory}, \emph{incomplete} (seed 5 to round 16 of 59; seeds 6, 7 round 0 only); no result to cite & --- \\
``Shuffled T passes the input-independence check in most or all seeds.'' & 80\% &
\lab{official} validity check: valid; no failed seed & valid \\
FM probe: Qwen2.5-14B-Instruct legal on 70--80\%, exact next board 35--50\%; frozen T better on exact transitions;
engine the ceiling & low &
\lab{exploratory}, mean of four sets. Legality: Qwen 0.062, frozen T 0.794, engine 1.000. Given-move exact next
board: 0.005, 0.961, 1.000 & --- \\
\bottomrule
\end{tabular}
\end{table*}

\subsection{Bidirectional extension}\label{app:B-bidir}

Written 2026-11-20 before any run and frozen that day; scored 2026-11-22 (Table~\ref{tab:B-bidir}). H-dir and
H-dist are the confirmatory family (Holm, $m = 2$); S-NI and S-disc are official secondaries.

\begin{table*}[t]
\centering
\footnotesize
\setlength{\tabcolsep}{3pt}
\caption{Bidirectional extension (confidence not stated for any item). Intervals as in Table~\ref{tab:B-main}.}
\label{tab:B-bidir}
\begin{tabular}{p{2.3in}p{2.6in}p{1.9in}}
\toprule
Prediction (paraphrase unless quoted) & Outcome & Recorded score \\
\midrule
H-dir: Bidirectional T has a lower end-phase share than T on G's boards (rounds 50--59), moderate effect &
\lab{official}: \emph{supports}; 0.792, [0.477, 0.987], Holm $p$ 0.0156 &
``Direction correct''; larger than moderate: drift reversed (opening collapse) in 6 of 7 seeds \\
H-dist: more coverage retention than G alone, possibly by a meaningful margin; realism non-inferiority less certain &
\lab{official}: \emph{refutes}; $-$0.147, [$-$0.350, 0.014], Holm $p$ 0.9531; realism co-condition held &
``Coverage: wrong.'' \\
S-NI (vs T on real states): ``I predict non-inferiority will not be established'' &
\lab{official}: \emph{inferior}; $-$0.514, [$-$0.686, $-$0.325] & ``Correct.'' \\
S-disc: lower round-59 mean disc count than T on G's boards &
\lab{official}: \emph{lower mean disc count}; 43.710 discs, [27.547, 52.897], $p$ 0.0078 & ``Correct.'' \\
Ratio: accepted backward share below 50\% in the opening, about 50\% in the middle, above 50\% in the end phase &
\lab{descriptive}: opening 0.466, middle 0.426, end 0.416 & ``Opening correct; end wrong.'' \\
Phase-balanced T vs Bidirectional T (descriptive): closer to the real phase histogram, lower end share and disc count,
possibly better coverage, some risk to realism &
\lab{exploratory}, \emph{incomplete} (seed 5 only) & ``Not scorable as planned (1 of 3 seeds).'' \\
\bottomrule
\end{tabular}
\end{table*}

The scoring record's summary: of the four labelled predictions, three match the official labels (H-dir, S-NI,
S-disc); the H-dist coverage prediction is wrong; the ratio prediction holds for the opening only; the phase-balanced
prediction cannot be scored on the planned three seeds.

\subsection{Reversible extension}\label{app:B-rev}

Written by the authors on 2026-11-21 before any run and frozen with the amendment that day; the extension is
exploratory (3 seeds, no test, no label). Scored on 2026-11-24 on the quantities the amendment names
(Table~\ref{tab:B-rev}).

\begin{table*}[t]
\centering
\footnotesize
\setlength{\tabcolsep}{3pt}
\caption{Reversible extension. All values \lab{exploratory}, \lab{descriptive}: means over seeds 5--7; no test.}
\label{tab:B-rev}
\begin{tabular}{p{2.3in}p{0.45in}p{2.4in}p{1.6in}}
\toprule
Prediction (paraphrase) & Conf. & Outcome & Recorded score \\
\midrule
1. Collapsed starts move closer to the real phase mix, more clearly at 30--100 than at 3--10 steps (convergence less
certain) & 70\% &
Phase TV, step 0 to 100: 0.565 to 0.549 (T on G's boards pool), 0.787 to 0.644 (bidirectional pool) &
``Correct (both parts, every seed).'' \\
2. Lower end-phase share than T on G's boards, rounds 50--59 & 90\% &
End share in the round-59 pool 0.387 vs 1.000 & ``Correct.'' \\
3. Lower opening share and lower training-copy rate than Bidirectional T (joint) & 70\% (joint) &
Opening 0.236 vs 0.901; train-copy 0.004 vs 0.685 & ``Correct (joint outcome, every seed).'' \\
4. Higher mean coverage retention than G alone & 60\% &
0.722 vs 0.664; paired +0.058 & ``Correct.'' \\
5. Falls short of the band within 0.05 of T on real states & 65\% &
0.722 vs 1.007; paired $-$0.285 & ``Correct (falls short of the band, in every seed).'' \\
\bottomrule
\end{tabular}
\end{table*}

The scoring record's summary: ``all five predictions came out as predicted, on the seed means and in every one of the
three seeds. These are descriptive readings on three seeds, not tests.''

\subsection{Corrected-kernel pilot, Stage 3}\label{app:B-mh}

Stage~3 scores $G_0$ log-likelihood on held-out human positions and four other pools. Predictions dated 2026-11-24
(worded with AI assistance), hashed before any Stage~3 computation (Table~\ref{tab:B-mh}).

\begin{table*}[t]
\centering
\footnotesize
\setlength{\tabcolsep}{3pt}
\caption{Corrected-kernel pilot, Stage 3. \lab{exploratory}, \lab{descriptive} (seeds 5--7, no test). diff = human
minus pool mean of $\log p_{G_0}$ in nats.}
\label{tab:B-mh}
\begin{tabular}{p{2.3in}p{0.6in}p{2.2in}p{1.65in}}
\toprule
Prediction (paraphrase unless quoted) & Conf. & Outcome & Recorded score \\
\midrule
Overall: the strict claim that humans score higher than all four pools in every phase fails & $\sim$85\% &
Fails in every seed: humans lose to the forward-only pool (end) and the bidirectional pool (opening) &
``Correct (every seed).'' \\
Random rollouts: ``humans score higher in the middle and end phases; opening separation weaker or inconsistent.'' &
75\% (middle/end) & Seed-mean diff: middle +31.54, end +19.97, opening +22.07 &
Middle/end ``correct''; opening ``not supported'' \\
Forward-only pool: no confident ordering in the end phase; pool may match or exceed humans & 55\% &
Humans lose the end phase in all 3 seeds (seed mean 4.51 nats) & ``Correct'' \\
Bidirectional pool: its opening positions score at least as high as human openings & 85\% &
Opening means: pool $-$9.49 vs human $-$14.99 & ``Correct (every seed).'' \\
Reversible-T pool (key): humans higher in at least two of three phases (seed means), with substantial overlap; not in
every phase or seed & 65\% &
Humans higher in all phases and seeds & ``Correct (3 of 3 phases $\ge$ 2)''; overlap small \\
\bottomrule
\end{tabular}
\end{table*}

\subsection{Corrected-kernel pilot, Stage 4}\label{app:B-mh4}

Stage~4 compares the uncorrected and Metropolis--Hastings-corrected kernels and direct $G_0$ sampling
(Appendix~\ref{app:H-mh}). The eight predictions (2026-11-24) were hashed before any Stage~4 computation; scored
2026-11-25, all eight are ``INCORRECT'' (Table~\ref{tab:B-mh4}).

\begin{table*}[t]
\centering
\footnotesize
\setlength{\tabcolsep}{3pt}
\caption{Corrected-kernel pilot, Stage 4. \lab{exploratory}, \lab{descriptive}; seeds 5--7, no test. Pairs of values:
real held-out starts, $G_0$ starts.}
\label{tab:B-mh4}
\begin{tabular}{p{3.3in}p{0.45in}p{2.2in}p{0.8in}}
\toprule
Prediction (paraphrase) & Conf. & Outcome & Score \\
\midrule
1. Depth 3: no noticeable difference (within $\sim$0.01--0.02 on coverage and realism, under 0.3 discs) & 90\% &
7 of 10 cells hold & ``INCORRECT'' \\
2. Creep: corrected mean discs stay within $\pm$0.8 of the start over 100 steps ($\pm$0.4 from $G_0$ samples) & 75\% &
$-$1.123, 0.071 (uncorrected 2.555, 2.647) & ``INCORRECT'' \\
3. Realism after 100 steps between 0.92 and 0.95 & 70\% & 0.988, 0.985 (uncorrected 0.939, 0.933) & ``INCORRECT'' \\
4. Coverage after 100 steps above uncorrected by +0.02 to +0.05 & 65\% & 0.027, 0.018 & ``INCORRECT'' \\
5. 55\% to 75\% of attempted steps accepted & 65\% & 0.332, 0.253 & ``INCORRECT'' \\
6. From collapsed pools: 30\% to 50\% fewer discs moved toward the middle game than uncorrected; faster realism
recovery on the Reversible-T pool & 70\% & $r$ = 0.301 (end-game pool), 0.098 (opening pool) & ``INCORRECT'' \\
7. Direct $G_0$ sampling beats both walks on coverage at every step count & 85\% & Strictly higher in 45 of 50 cells &
``INCORRECT'' \\
8. Fixes creep and protects realism, adds little at depth 3, slows recovery; would not yet fix the loop & 65\% &
Items 2, 3, 1 no; 6(a) yes & ``INCORRECT'' \\
\bottomrule
\end{tabular}
\end{table*}
\section{Setup details}\label{app:C}

Design values are pre-registered settings; measured values carry their label. Full per-seed logs will be released.

\subsection{Models and training budgets}\label{app:C-models}

Each run's real data are 2000 WTHOR training games (2018--2024), the seed games, which give 122,452 transition triples
(position, move, next position); a disjoint set of 2000 judge games defines the seed partition.
G and T share one transformer architecture; the engine only checks T's next board, never computes it, and no legal-move
mask is applied (Table~\ref{tab:C-models}).
Round-0 budgets are the predecessor study's calibration (each model trains to its validation-loss minimum, at most
16000 steps); every arm of a seed loads the identical round-0 fits.
T and $T_b$ sample at temperature 1.0 (\lab{post hoc} code check for T).
Loop settings: rounds 0--59, pool $M = 30000$ boards per round, arm's share $\lambda = 1/2$, chain depth $d = 3$,
proposal cap $20 \times M$ draws, replace regime with G continuing from its weights, batch 256 (sampling 512), seeds
5--11, endpoint window rounds 50--59.

\begin{table}[t]
\centering
\footnotesize
\setlength{\tabcolsep}{2pt}
\caption{Models and training budgets (pre-registered design; batch 256).}
\label{tab:C-models}
\begin{tabular}{@{}p{1.5cm}p{3.1cm}p{3.4cm}@{}}
\toprule
Model & Input $\rightarrow$ output & Budget \\
\midrule
G (about 4.7M non-emb.) & none $\rightarrow$ 64 squares & 2300 steps at round 0; then 1.210 passes over the pool per round \\
T (4,808,772) & (side, board) $\rightarrow$ (move, next board) & 6400 steps at round 0; frozen \\
Shuffled T & as T, inputs redrawn at random every batch & 6400 steps (logged); frozen \\
Closed-loop T & as T, then its own accepted steps & as T, then $\max(1, \mathrm{round}(1.210\,n/256))$ steps per round \\
$T_b$ (backward) & (board after, side that moved) $\rightarrow$ (move, predecessor) & 6400 steps; once per seed \\
\bottomrule
\end{tabular}
\end{table}

\subsection{Gates and what they certify}\label{app:C-gates}

No gate certifies realism or reachability from the initial position (Table~\ref{tab:C-gates}).
G's boards carry no side to move: it is set by disc parity (Black if even), or the other side if the parity side cannot
move; boards where neither side can move are terminal, and real anchors keep their recorded side.

\begin{table*}[t]
\centering
\footnotesize
\setlength{\tabcolsep}{3pt}
\caption{Gates and engine-executed steps (pre-registered definitions).}
\label{tab:C-gates}
\begin{tabular}{p{3.2cm}p{7.6cm}p{6.0cm}}
\toprule
Gate (used by) & Certifies & Does not certify \\
\midrule
\emph{board\_valid} (G's boards; Shuffled-T steps) & centre occupied, 4--64 discs, occupied squares one 8-connected
  group & reachability; realism; side to move \\
\emph{transition\_valid} (every T step) & T's own move is legal and T's next board equals the engine's result exactly &
  realism of the next board; reachability of the chain start; human-likeness \\
Backward gate (every $T_b$ step) & the move is a placement, legal in the proposed predecessor, which it maps exactly to
  the current board, consistent with the pass rule & plausibility or reachability of the predecessor; predecessors
  through a pass are never proposed \\
Engine-executed steps (Reversible T) & no rejection: T chooses among legal moves, $T_b$ among the engine's exact
  predecessors; the engine computes every board & realism; reachability; that the learned choices preserve the real
  distribution \\
Metropolis--Hastings (kernel-only pilot) & invariance of a target given by \Gz's density on \emph{board\_valid} boards,
  on the states the walk reaches & that the target is the real distribution; that all states are reachable \\
\bottomrule
\end{tabular}
\end{table*}

\subsection{Arms}\label{app:C-arms}

G retrains each round on $M/2$ of its own gated boards plus $M/2$ from the arm's source (Table~\ref{tab:C-arms}); T is
frozen after round 0 except in Closed-loop T. Extension arms use the same loop and the seed's main-study round-0 fits.

\begin{table*}[t]
\centering
\footnotesize
\setlength{\tabcolsep}{3pt}
\caption{Arms (pre-registered). Chains have depth 3 and, unless stated, start from G's gated boards.}
\label{tab:C-arms}
\begin{tabular}{p{2.6cm}p{9.0cm}p{5.2cm}}
\toprule
Arm & Arm's share of the pool ($M/2$) & Status \\
\midrule
G alone & none ($M$ gated G boards) & C1a comparator \\
T on G's boards & final boards of T chains (\emph{transition\_valid}) & C1a, C2 (confirmatory) \\
Replay & real seed positions & C1b comparator \\
T on real states & final boards of T chains from real seed-game states & C1b (labelled secondary) \\
Frozen \Gz & samples of the seed's round-0 G & C2a comparator \\
Shuffled T & final boards of Shuffled-T chains (\emph{board\_valid} only) & C2b comparator \\
Random T & final boards of chains of uniformly random legal moves (engine) & secondary (learned vs random) \\
Closed-loop T & as T on G's boards, T retrained on its accepted steps & exploratory; seed 5 stopped after round 16, seeds 6--7 after round 0; no result \\
\midrule
Bidirectional T & each step backward ($T_b$) with probability 1/2, else forward (T) & confirmatory in its amendment; seeds 5--11, all complete \\
Phase-balanced T & chain direction and start phase drawn to move G's phase histogram toward the seed positions' & exploratory; only seed 5 complete \\
Reversible T & engine-executed steps, backward with probability 1/2 & exploratory; seeds 5--7, all complete \\
\bottomrule
\end{tabular}
\end{table*}

\subsection{Chain rules}\label{app:C-chains}

Starts are used once in draw order; terminal boards are not starts. A chain stops at $d = 3$ accepted steps, a terminal
board or its first rejected step, and contributes its last accepted board (nothing if its first step fails). Chains
refill until the share of $M/2$ is full, within the cap.
No main-study round hit the cap (0 of 2891; \lab{post hoc} audit check). Inside a chain the side to move follows the
pass rule. The bidirectional extension stops forward at game over and backward at the opening position; the reversible
extension allows game-over starts, counts a stay as a step and needs no refill.

\subsection{Stage A and evaluation}\label{app:C-eval}

Before a run starts, each gate it uses must accept at least 0.10 of 1000 fresh inputs; all 49 main-study runs started
and completed, none degenerate (\lab{official}).
Every round 2000 samples of G are compared with a fixed reference of 2000 test positions that occur in no seed game or
anchor pool up to symmetry, stratified by phase. Realism and coverage are $k$-NN precision and coverage under Hamming
distance ($k = 5$, reference radii); retention is the mean over rounds 50--59 divided by the round-0 value.
Round-0 coverage averaged 0.939 over seeds; fresh held-out real positions reach 0.971 (\lab{descriptive}).

\subsection{Related work comparison}\label{app:C-related}

\begin{table*}[t]
\centering
\footnotesize
\setlength{\tabcolsep}{3pt}
\begin{tabular}{@{}p{1.45in}p{0.95in}p{1.0in}p{1.05in}p{0.75in}p{1.55in}@{}}
\toprule
Work & Where new samples start & How new samples are made & Verification & Recursive generator loop & What we add \\
\midrule
Model collapse \cite{shumailov2024collapse,alemohammad2024mad} & Generator's own outputs & Whole samples & None & Yes &
  Collapse when samples are built by verified transitions, and its mechanism \\
Real-data mixing and accumulation \cite{bertrand2024stability,gerstgrasser2024inevitable,dey2024universality} &
  Real and generated data & Whole samples & None & Yes & The start state of amplification, not only the real fraction,
  decides coverage \\
Verifier-selected synthetic data \cite{feng2025verification} & Generator's own outputs & Whole samples, then selected &
  Verifier ranks or filters whole samples & Yes & Exact step-level verification of constructed samples; validity
  without coverage \\
Self-correcting generation \cite{gillman2024selfcorrecting} & Generator's own outputs & Whole samples, then corrected
  by a simulator & Correction toward valid samples & Yes & Rejecting steps instead of correcting samples, and new
  states built by a learned kernel \\
Branched model rollouts \cite{janner2019mbpo,lai2020bmpo} & Real states & Short rollouts of a learned dynamics model &
  None & No (policy optimization) & Branched rollouts as recursive training data, gated step by step, and why
  branching from generated states drifts \\
Editing real data (ToEdit; \citealt{zhu2025toedit}) & Real data & Local token edits & None & Yes (language models) &
  Learned transitions with exact verification, and the failure when edits start from generated data \\
Learned transition operators \cite{bengio2013dae} & Any state & Iterating a learned kernel & None & No & A
  recursive-training consequence of a kernel that cannot be stationary \\
\bottomrule
\end{tabular}
\caption{How the closest work differs from ours along the axes our experiments vary.}
\label{tab:related}
\end{table*}
\section{Per-seed coverage}\label{app:D}

Table~\ref{tab:D-cov} gives coverage retention per seed for every arm of the main study and for the extension arms; the
main-study values are the inputs of the \lab{official} contrasts in Appendix~\ref{app:A}. Full per-seed logs (every
metric, stratum and round, and the per-seed Shuffled-T input-independence check) will be released with the code.

\begin{table*}[t]
\centering
\scriptsize
\setlength{\tabcolsep}{3pt}
\caption{Coverage retention (rounds 50--59 / round 0) per arm and seed, with the mean and seed range over the seeds
run (\lab{descriptive}; main-study per-seed values are the inputs of the \lab{official} contrasts). Bidirectional T:
pre-registered descriptive view of the bidirectional extension. Reversible T: \lab{exploratory}, descriptive
(seeds 5--7).}
\label{tab:D-cov}
\begin{tabular}{lccccccccl}
\toprule
Arm & 5 & 6 & 7 & 8 & 9 & 10 & 11 & Mean & Seed range \\
\midrule
G alone & 0.641 & 0.684 & 0.667 & 0.665 & 0.701 & 0.537 & 0.606 & 0.643 & [0.537, 0.701] \\ %
T on G's boards & 0.328 & 0.369 & 0.424 & 0.388 & 0.323 & 0.401 & 0.364 & 0.371 & [0.323, 0.424] \\ %
T on real states & 0.997 & 1.021 & 1.004 & 1.015 & 1.007 & 1.004 & 1.023 & 1.010 & [0.997, 1.023] \\ %
Replay & 1.007 & 1.021 & 1.004 & 1.011 & 1.001 & 1.011 & 1.019 & 1.010 & [1.001, 1.021] \\ %
Frozen \Gz & 0.986 & 0.997 & 0.997 & 0.993 & 0.990 & 0.990 & 0.993 & 0.992 & [0.986, 0.997] \\ %
Random T & 0.298 & 0.314 & 0.288 & 0.305 & 0.318 & 0.297 & 0.304 & 0.303 & [0.288, 0.318] \\ %
Shuffled T & 1.004 & 1.019 & 1.003 & 1.008 & 1.003 & 1.000 & 1.009 & 1.007 & [1.000, 1.019] \\ %
\midrule
Bidirectional T & 0.388 & 0.335 & 0.633 & 0.270 & 0.764 & 0.465 & 0.616 & 0.496 & [0.270, 0.764] \\ %
Reversible T & 0.665 & 0.705 & 0.797 & -- & -- & -- & -- & 0.722 & [0.665, 0.797] \\ %
\bottomrule
\end{tabular}
\end{table*}
\section{Foundation-model probe}\label{app:F}

The probe is \lab{exploratory} (one table, no test, outside every Holm family): Qwen2.5-14B-Instruct (Apache~2.0)
ran in the pre-registered primary role on an NVIDIA A100-SXM4-40GB on 2026-11-18, with the frozen code.
It saw a seeded subset (seed 4646) of 500 positions from each of the four E1 sets (held-out, never-played, and the
two symmetry sets), once choosing its own move and giving the next board (\emph{own}) and once given the set's move
(\emph{given}).
The prompt was its chat template, a fixed system message, three worked examples from the seed games with the
engine's exact answers, and the question (move rule, board with coordinates, answer format).
Decoding was greedy (at most 160 new tokens); answers were parsed and scored exactly against the engine through
the same text path as the engine oracle, unparsed answers counting as wrong and \emph{move legal} counting only
fully parsed answers.

\begin{table}[t]
\centering
\footnotesize
\caption{Pre-registered summary (\lab{exploratory}): mean of the four set rates (no interval).}
\label{tab:F-summary}
\begin{tabular}{@{}lcc@{}}
\toprule
Row & Legal (own) & Exact (given) \\
\midrule
Engine oracle (scorer check) & 1.000 & 1.000 \\ %
Random text (floor) & 0.136 & 0.000 \\ %
Frozen T (7 seeds) & 0.794 & 0.961 \\ %
Qwen2.5-14B-Instruct & 0.062 & 0.005 \\ %
\bottomrule
\end{tabular}
\end{table}

A \lab{post hoc} check from the saved run found 0 convention mismatches over 11877 transitions, and the engine's
answers through the text path scored 1.000 on every metric and set. Because unparsed answers count as not legal,
the foundation model's legality is a lower bound: if every unparsed own-task answer had held a legal move, it would
be at most 0.226, 0.222, 0.216 and 0.192 in the four sets (\lab{post hoc} bound).
\section{Predecessor study summary}\label{app:G}

The predecessor study was pre-registered (frozen on 2026-11-04, before any run) with 3 seeds (0--2) and rounds 0--59:
a round-0 pilot comparing T chains from real states with G (H0); a gate study in which T trained on its own gated
proposals (Phase~1; H1, H2); and recursive training of G with T chains from real states (Phase~2; H3--H5).
Its endpoint is retention at round 59; each contrast applies a one-sample $t$-test to the per-seed paired differences
with Holm-adjusted $t$ intervals per family and SESOI 0.05 labels. Table~\ref{tab:G-summary} gives the headline
contrasts.
Under the human-likeness gate T kept 0.832 of its round-0 top-1 human move match at round 59, against 0.292 with no
gate (\lab{descriptive}, seed means).
Its evaluation reference overlapped the seed positions (449 of 2000, 22.45\%), so its numbers are not comparable with
the main study's and enter it only through one pre-registered pooled secondary analysis (Appendix~\ref{app:A}). The
main study's learned-versus-random contrast (chains from G's boards) is a conceptual replication of H4: 0.034, 95\%
interval [$-$0.000, 0.062], \emph{inconclusive} (\lab{official}, secondary, unadjusted).

\begin{table}[t]
\centering
\footnotesize
\setlength{\tabcolsep}{2pt}
\caption{Predecessor study, headline contrasts (3 seeds; \lab{official}; interval at its Holm level). H0: round 0, 250
games, T at depth 3. H1: T's top-1 human move match retention vs no gate. H3--H5: G's retention, depth-3 chains.}
\label{tab:G-summary}
\begin{tabular}{@{}llrll@{}}
\toprule
H & Contrast (metric) & Diff. & Interval & Label \\
\midrule
H0 & T $-$ G (realism) & $-$0.002 & [$-$0.009, 0.005] & refutes \\
H0 & T $-$ G (novelty) & $-$0.663 & [$-$0.760, $-$0.567] & refutes \\
H1 & validity gate & 0.279 & [0.158, 0.401] & supports \\
H1 & validity + diversity & 0.123 & [$-$0.033, 0.278] & inconclusive \\
H1 & validity + human & 0.540 & [0.246, 0.835] & supports \\
H3 & vs G alone (realism) & 0.131 & [$-$0.112, 0.373] & inconclusive \\
H4 & vs Random T (realism) & 0.111 & [0.086, 0.135] & supports \\
H5 & vs Replay (novelty) & 0.027 & [$-$0.038, 0.092] & inconclusive \\
\bottomrule
\end{tabular}
\end{table}

H2 (secondary) has no test. H3's recall co-condition failed (lower bound $-$0.225); H4's Holm $p$ was 0.0025 (98.3\%
interval).
\section{Follow-up studies}\label{app:H}

Three follow-ups, each frozen before its own runs, asked whether unanchored amplification can avoid the drift toward
the end game; unless a label says otherwise, every number here is descriptive.

\subsection{The bidirectional extension}\label{app:H-bidir}

A pre-registered amendment (frozen 2026-11-20; official contrasts in Appendix~\ref{app:A-bidir}) added a backward
model $T_b$ to the loop of T on G's boards, each chain step going backward with probability 1/2 through an exact
reverse-transition gate (Bidirectional T, seeds 5--11, 60 rounds).%
Backward steps were accepted less often than forward ones in every phase (0.860 vs 0.916 opening, 0.586 vs 0.790
middle, 0.581 vs 0.823 end), and in 6 of 7 seeds G collapsed toward the opening instead of the end game
(Table~\ref{tab:H-bidir}; \lab{post hoc}).%
In the \lab{exploratory, incomplete} Phase-balanced T arm (distribution-informed; only seed 5 finished) G stayed
out of the end game (end share 0.068, coverage retention 0.579 vs 0.388) but concentrated in the middle phase
(0.928; phase TV to the real seed positions 0.599 vs 0.620 for Bidirectional T).

\begin{table}[t]
\centering
\caption{Bidirectional T per seed, rounds 50--59 (\lab{descriptive}, pre-registered descriptive views; Open.\ and
Copy: \lab{post hoc}). Open., End: phase shares of G's evaluation sample; Cov., Real.: retention over round 0;
Copy: train-copy rate.}
\label{tab:H-bidir}
\footnotesize
\setlength{\tabcolsep}{4pt}
\begin{tabular}{lrrrrr}
\toprule
Seed & Open. & End & Cov. & Real. & Copy \\
\midrule
5 & 0.955 & 0.020 & 0.388 & 1.036 & 0.707 \\
6 & 0.969 & 0.017 & 0.335 & 1.035 & 0.775 \\
7 & 0.801 & 0.119 & 0.633 & 1.013 & 0.573 \\
8 & 0.989 & 0.004 & 0.270 & 1.030 & 0.762 \\
9 & 0.532 & 0.302 & 0.764 & 0.984 & 0.371 \\
10 & 0.902 & 0.057 & 0.465 & 1.022 & 0.692 \\
11 & 0.006 & 0.926 & 0.616 & 0.960 & 0.000 \\
\midrule
Mean & -- & 0.206 & 0.496 & 1.011 & -- \\
\bottomrule
\end{tabular}
\end{table}

\subsection{The reversible extension}\label{app:H-rev}

An \lab{exploratory} extension (frozen 2026-11-21; seeds 5--7, no test, every run complete): learned
policies choose only the action and the engine applies it, backward via exact retrograde enumeration, so no step is
rejected; each round's pool is 15,000 of G's samples plus 15,000 three-step chain finals, for 60 rounds.
Reversible T retained 0.722 of its coverage, above G alone in every seed (by 0.058 [0.020, 0.130]), with almost no
train copies, but below T on real states (Table~\ref{tab:H-rev}); its realism retention (0.874, supplementary,
requested after the runs) matched G alone's, and seed 5 still ended mostly in the end phase (G end share 0.716).
A pre-specified kernel check (no refits, 100 steps) crept slowly from real held-out starts toward the end game (end
share 0.345 to 0.384, realism 0.976 to 0.870) and moved collapsed pools only part of the way back; its recorded
certification-failure count of 0 is not a measurement (Appendix~\ref{app:I-audit}; invariance of the exact kernels:
Appendix~\ref{app:T}).

\begin{table}[t]
\centering
\caption{Reversible extension per arm, seed mean over seeds 5--7 (\lab{exploratory, descriptive}, pre-specified;
Real.\ ret.: \lab{supplementary}). Cov.\ and Real.\ ret.: rounds 50--59 over round 0; Copy: train-copy rate,
rounds 50--59; G end: G's logged end share, rounds 50--59; Pool end: end share of the round-59 pool.}
\label{tab:H-rev}
\footnotesize
\setlength{\tabcolsep}{3pt}
\begin{tabular}{lrrrrr}
\toprule
Arm & Cov.\ ret. & Copy & G end & Pool end & Real.\ ret. \\
\midrule
Reversible T & 0.722 & 0.004 & 0.377 & 0.387 & 0.874 \\
T on G's boards & 0.374 & 0.000 & n/a & 1.000 & 1.018 \\
T on real states & 1.007 & 0.138 & n/a & 0.403 & 1.010 \\
G alone & 0.664 & 0.056 & n/a & n/a & 0.873 \\
Bidirectional T & 0.452 & 0.685 & 0.056 & 0.037 & 1.028 \\
\bottomrule
\end{tabular}
\end{table}

\subsection{The corrected-kernel pilot}\label{app:H-mh}

An \lab{exploratory}, kernel-only pilot (frozen 2026-11-24; no loop, no refits) accepted each reversible proposal
with the exact Metropolis--Hastings probability for a target $\propto p_{G_0}(y)$ on valid boards with the parity
side to move, which excludes 2,199 of 119,650 seed positions (1.84\%).%
Stage 1 passed (52 tests); Stage 2's exact-enumeration projection (62.4 h central against a 24 h gate) failed, and
two dated amendments before any Stage 4 data cut the design from 2,000 to 500 chains per start set and raised the time limits;
in Stage 3, $G_0$ scored both collapsed pools above human positions of the same phase.
In Stage 4 (seeds 5--7, 100 attempted steps; Table~\ref{tab:H-mh}) the correction kept realism near its start and
removed the forward creep (+2.555 and +2.647 discs uncorrected; 0.071 corrected on $G_0$ starts, $-$1.123 on real
held-out starts), but shifted the collapsed pools toward the middle game far less (1.376 / 4.572 and 0.642 /
6.531, corrected / uncorrected); all eight dated predictions were scored incorrect under the frozen rules.

\begin{table*}[t]
\centering
\caption{Corrected-kernel pilot, Stage 4 (\lab{exploratory, descriptive}; means over seeds 5--7, 500 starts per
set): step 0 (shared start) and step 100 for the uncorrected (Unc.) and corrected (Corr.) kernels; Acc.: accepted
state changes of the corrected kernel per attempted step. Direct $G_0$ baseline: coverage 0.969, realism 0.981,
mean discs 35.59.}%
\label{tab:H-mh}
\footnotesize
\begin{tabular}{lrrrrrrrrrr}
\toprule
 & \multicolumn{3}{c}{Coverage} & \multicolumn{3}{c}{Realism} & \multicolumn{3}{c}{Mean discs} & \\
\cmidrule(lr){2-4}\cmidrule(lr){5-7}\cmidrule(lr){8-10}
Start set & 0 & Unc. & Corr. & 0 & Unc. & Corr. & 0 & Unc. & Corr. & Acc. \\
\midrule
Real held-out & 0.979 & 0.934 & 0.961 & 0.987 & 0.939 & 0.988 & 33.84 & 36.39 & 32.72 & 0.332 \\
$G_0$ samples & 0.970 & 0.940 & 0.958 & 0.979 & 0.933 & 0.985 & 35.27 & 37.92 & 35.35 & 0.253 \\
Collapsed (T on G's boards) & 0.364 & 0.436 & 0.398 & 0.995 & 0.902 & 0.995 & 62.08 & 57.51 & 60.70 & 0.229 \\
Collapsed (Bidirectional T) & 0.428 & 0.645 & 0.501 & 0.997 & 0.987 & 0.996 & 10.96 & 17.49 & 11.60 & 0.562 \\
Reversible-T pool & 0.759 & 0.826 & 0.835 & 0.922 & 0.901 & 0.969 & 37.69 & 40.53 & 39.30 & 0.221 \\
\bottomrule
\end{tabular}
\end{table*}
\providecommand{\needsdata}[1]{\nosrc{#1}}
\providecommand{\Sterm}{S_{\mathrm{term}}}
\providecommand{\Kstop}{K_{\mathrm{stop}}}
\providecommand{\Gbar}{\bar G}
\providecommand{\Wone}{W_1}
\providecommand{\Cov}{\operatorname{Cov}}
\providecommand{\Var}{\operatorname{Var}}
\providecommand{\sd}{\operatorname{sd}}

\section{Theory of temporal drift}\label{app:T}\label{app:theory}

This appendix gives the formal model behind Section~\ref{sec:theory}, its
assumptions and complete proofs. Each result carries a status:
\status{proved} (follows from the definitions alone),
\status{proved under A$k$} (conditional on the stated assumption),
\status{empirical} (a measurement) or%
\status{conjecture}. Every result about disc counts concerns
\emph{marginal laws of the disc count}; none of them is a statement about
coverage, which is measured, not derived.

\subsection{Model}\label{app:model}\label{app:T-model}

\begin{table}[t]
\centering\footnotesize
\setlength{\tabcolsep}{3pt}
\caption{Notation. $\Gbar$ (mean chain gain) is unrelated to the generator $G$.}
\label{tab:notation}\label{tab:T-notation}
\begin{tabular}{@{}p{0.25\columnwidth}p{0.69\columnwidth}@{}}
\toprule
Symbol & Meaning \\
\midrule
$S$ & finite set of boards with a side to move: the \texttt{board\_valid} boards the generator can produce (not necessarily reachable in a game) and the real positions (anchors)\\
$\Sterm\subseteq S$ & terminal boards: neither side has a legal move\\
$F\subseteq S\setminus\Sterm$ & forced-pass positions: the side to move has no legal move, the other side has one (occur only among real anchors, A1(b))\\
$\phi(x)$ & disc count, $\phi\in\{4,\dots,64\}$; range $R:=60$\\
phases & opening $\phi\le23$, middle $24\le\phi\le43$, end $\phi\ge44$\\
$P$; $p$ & law of the seed-game positions (anchors); its $\phi$-marginal\\
$G$ & whole-board generator (neural)\\
$T$ & transition model (neural), frozen after round 0\\
$K$ & proposal kernel of the arm's stepper from $x\notin\Sterm$: the learned $T$ (both $T$ arms), a uniformly random legal move applied by the engine (Random $T$ arm), the shuffled $T$ (its control, Shuffled $T$)\\
$g(x,y)$ & \texttt{transition\_valid} gate, $\in\{0,1\}$\\
$\Kstop$ & gated sub-stochastic kernel, $\Kstop(x,y)=K(x,y)g(x,y)$\\
$q(x)$ & first-step acceptance $\Kstop(x,S)$; $q:=0$ on $\Sterm$\\
$d=3$ & maximum number of accepted steps per chain\\
$\sigma$ & number of accepted steps of a chain\\
$\lambda=\tfrac12$ & mixing weight of the amplified share\\
$M=30{,}000$ & pool size\\
$\mu$ & law of chain starts ($\hat G_t$ or $P$)\\
$\theta(\mu),\mu^\circ,\mu^{\mathrm{term}}$ & $\mu(\Sterm)$; $\mu$ conditioned on $S\setminus\Sterm$; $\mu$ conditioned on $\Sterm$\\
$\mu_q$ & selected start law $q\mu/\EE_\mu[q]$; $P_q$ for $\mu=P$\\
$A(\mu)$ & law of an amplified state; $a^\star$: $\phi$-marginal of $A(P)$\\
$\Delta(x)$ & expected disc gain of a contributing chain from $x$\\
$\Gbar,B,\kappa$ & mean chain gain, selection term (on non-terminal starts), terminal-drop correction, subtracted separately (Lemma~\ref{lem:decomp})\\
$\hat G_t$; $\nu_t$; $m_t$ & law of $G$'s \texttt{board\_valid}-gated samples that build pool $t$; its $\phi$-marginal; its mean\\
$\Pi_t$; $\pi_t$; $\hat\pi_t$ & population law of pool $t$; its $\phi$-marginal; the $\phi$-histogram of the realized pool\\
$\eta_{\mathrm{fit}},\ \varepsilon_{\mathrm{fit}}$ & refit error in TV (A2) and its mean/W$_1$ form, $\varepsilon_{\mathrm{fit}}=60\eta_{\mathrm{fit}}$\\
$D_t$ & finite-pool sampling error of the pool mean (Lemma~\ref{lem:pool})\\
$\delta$ & failure probability of a high-probability bound\\
$\rho$ & refit inertia (Remark~\ref{rem:inertia})\\
$\alpha$ & significance level of the statistical tests (not used here)\\
\bottomrule
\end{tabular}
\end{table}

\paragraph{Phases.} Reference positions are phased by ply (0--19, 20--39, 40+),
which equals the disc phases of Table~\ref{tab:notation} without passes; all
results use disc phases.%

\paragraph{Chains.} A chain starts at $X_0=x\notin\Sterm$. For
$s=0,1,\dots$: the chain stops if $s=d$ or $X_s\in\Sterm$; otherwise a proposal
$Y\sim K(X_s,\cdot)$ is drawn, and the chain stops if $g(X_s,Y)=0$, else
$X_{s+1}:=Y$. Thus a chain runs until $d$ accepted steps, a terminal state, or
the first rejection, and $\PP(\sigma\ge1\mid X_0=x)=q(x)$. It contributes
$X_\sigma$ if $\sigma\ge1$ and nothing if $\sigma=0$. A terminal start is
discarded; we set $\sigma:=0$ for it, consistent with $q=0$ on $\Sterm$.
For a law $\mu$ with $\bar q:=\EE_\mu[q]>0$ define
\begin{gather*}
\mu_q(x)=\frac{q(x)\mu(x)}{\bar q},\quad
A(\mu)=\Law(X_\sigma\mid\sigma\ge1),\ X_0\sim\mu,\\
\Delta(x)=\EE\big[\phi(X_\sigma)-\phi(x)\,\big|\,X_0=x,\,\sigma\ge1\big],
\end{gather*}
the last defined when $q(x)>0$.

\paragraph{Rounds.} The index $t$ counts refits. Pool $t$ consists of
$(1-\lambda)M$ gated samples of the current generator (law $\hat G_t$) and
$\lambda M$ amplified states from chains whose starts are drawn from
$\mu_t=\hat G_t$ (unanchored) or $\mu_t=P$ (anchored). $G$ is then trained,
continuing from its current weights, on this freshly generated pool, and
$\hat G_{t+1}$ is the law of its gated samples afterwards. The population law
of pool $t$ is
\begin{equation}\label{eq:pool}
\begin{aligned}
\Pi_t&=(1-\lambda)\,\hat G_t+\lambda\,A(\mu_t),\\
\pi_t&=(1-\lambda)\,\nu_t+\lambda\,a_t,
\end{aligned}
\end{equation}
with $a_t$ the $\phi$-marginal of $A(\mu_t)$. $t$ is the logged round (round 0
fits nothing): pool $t$ is built from $G$ after the refit of round $t-1$ (law
$\hat G_t$, mean $m_t$, ``the start of round $t$'').

\subsection{Assumptions}\label{app:assumptions}\label{app:T-assumptions}

\begin{assumption}[A1: implementation invariants]\label{as:impl}
\begin{enumerate}
\item[(a)] \emph{Time homogeneity.} $T$, its sampling temperature and the gate
are fixed after round 0, so $K$, $\Kstop$ and $q$ do not depend on $t$.
\item[(b)] \emph{Disc increments.} The side to move of a generated board is
set by disc parity, with fallback to the other side when the parity side has
no legal move (boards where neither side can move are discarded as chain
starts; they stay in the generator's own share); a real
anchor keeps its recorded side to move. Inside a chain the side to move is
tracked, not taken from parity: after an accepted step the opponent moves if
it has a legal move, otherwise the same side moves again (the opponent
passes, as in Othello), and the chain ends if neither side can move. The
\texttt{transition\_valid} gate accepts a pass only from a position whose side
to move has no legal move, and such positions ($F$) occur only among real
anchors. Hence a pass can only be the first step of a chain started at
$x\in F$, and every other accepted step places exactly one disc. (The
Shuffled $T$ control is gated by \texttt{board\_valid} instead, and is%
not covered by (b).)
\item[(c)] \emph{Sampling.} Given the models of round $t$, the own share is
$(1-\lambda)M$ i.i.d.\ draws from $\hat G_t$; every chain, including each
replacement of a chain with $\sigma=0$, draws a fresh start from $\mu_t$
(terminal starts are discarded as chain starts and redrawn); chains are
independent of each other. In the anchored arm they are also independent of
the own share. In the unanchored arms the chain starts are taken from the
\emph{same} gated draws that fill the own share, so the two halves of a pool
are dependent (each draw can enter the pool twice: as itself and through its
chain).
\item[(d)] \emph{No shortfall.} The proposal cap was never reached, so the
amplified share always holds exactly $\lambda M$ states (in particular
$\EE_{\mu_t}[q]>0$ in every round).
\end{enumerate}
\end{assumption}
\noindent\emph{Check} (post hoc). (b): in all 11{,}228 replayed contributing
chains (7 seeds, frozen $T$) the disc gain equalled the accepted steps minus one
pass at a forced-pass anchor. (c): code inspection; without fresh starts for%
replacement chains the term $B$ below would vanish, and the saved pools' excess is
matched with the measured $B_t$ (mean error $0.05$, $0.03$), not without it ($0.17$, $0.09$).%
(d): $0$ of $2{,}891$ E2 rounds reached the proposal cap.%

\begin{assumption}[A2: refit closeness in total variation]\label{as:tv}
For every $t$, $\TV(\nu_{t+1},\hat\pi_t)\le\eta_{\mathrm{fit}}$: after training
on pool $t$, the disc-count law of $G$'s gated samples is within
$\eta_{\mathrm{fit}}$ in total variation of the disc-count histogram of that
pool.
\end{assumption}
\noindent\emph{Measured} \status{empirical, post hoc}. On the 63 saved pairs
(three arms, 7 seeds, $G$ after rounds 10, 30, 59 against its training pool)
$\eta_{\mathrm{fit}}$ averaged $0.037$ (range $0.004$--$0.104$, partly measurement%
noise); the mean error $|m_{t+1}-\bar\phi(\hat\pi_t)|$ averaged $0.08$--$1.34$
discs per arm and round, far below $60\eta_{\mathrm{fit}}$ (up to $6.2$).

Finite-pool sampling error needs no further assumption: given A1(c)--(d) it is
bounded in Lemma~\ref{lem:pool}. All results use A2 only through
$|m_{t+1}-\bar\phi(\hat\pi_t)|\le\varepsilon_{\mathrm{fit}}$,
$\Wone(\nu_{t+1},\hat\pi_t)\le\varepsilon_{\mathrm{fit}}$ and
$|\nu_{t+1}(E)-\hat\pi_t(E)|\le\eta_{\mathrm{fit}}$ for events $E$, with
$\varepsilon_{\mathrm{fit}}:=60\eta_{\mathrm{fit}}$ (Lemma~\ref{lem:tv});
directly measured mean or W$_1$ errors may replace $60\eta_{\mathrm{fit}}$.

\subsection{Lemmas}\label{app:lemmas}\label{app:T-lemmas}

\begin{lemma}[finite-pool sampling error; \status{proved under A1(c),(d)}]\label{lem:pool}
Let $\mathcal F_t$ contain everything up to the models of round $t$, and
$D_t:=\bar\phi(\hat\pi_t)-\EE_{\pi_t}[\phi]$, where $\bar\phi(\hat\pi_t)$ is the
pool's mean disc count. Then:
\begin{enumerate}
\item[(a)] $\EE[D_t\mid\mathcal F_t]=0$ and
$\PP(|D_t|\ge u\mid\mathcal F_t)\le2e^{-2Mu^2/R^2}$; so
$|D_t|\le\varepsilon_{\mathrm{samp}}(\delta):=R\sqrt{\ln(2/\delta)/(2M)}$ with
probability $\ge1-\delta$ ($0.56$ discs at $\delta=0.01$).
\item[(b)] For deterministic weights $w_0,\dots,w_{t-1}$,
$\PP\big(|\sum_s w_sD_s|\ge u\big)\le2\exp\!\big(-2Mu^2/(R^2\sum_sw_s^2)\big)$,
and the one-sided bound holds without the factor 2.
\item[(c)] $\EE[\TV(\hat\pi_t,\pi_t)\mid\mathcal F_t]\le\tfrac12\sqrt{61/M}=0.023$,
and $\TV(\hat\pi_t,\pi_t)\le0.023+\sqrt{\ln(1/\delta)/(2M)}$ ($0.031$ at
$\delta=0.01$) with probability $\ge1-\delta$. For one event $E$,
$|\hat\pi_t(E)-\pi_t(E)|\le\sqrt{\ln(2/\delta)/(2M)}$ ($0.0094$) with
probability $\ge1-\delta$.
\item[(d)] $\EE[\Wone(\hat\pi_t,\pi_t)\mid\mathcal F_t]\le R/(2\sqrt M)=0.17$, and
$\Wone(\hat\pi_t,\pi_t)\le\varepsilon^{W}_{\mathrm{samp}}(\delta):=0.17+R\sqrt{\ln(1/\delta)/(2M)}$
($0.70$ at $\delta=0.01$) with probability $\ge1-\delta$.
\end{enumerate}
Bounds stated for all 60 rounds at once follow by replacing $\delta$ with
$\delta/60$. \emph{Unanchored arms (shared draws, A1(c)).} Group each gated draw
with the contributed state of the chain started from it, if any: a group
enters the pool at most twice, so the sum of squared ranges is at most $2MR^2$
instead of $MR^2$, and every constant of (a)--(d) is multiplied by $\sqrt2$:
$\varepsilon_{\mathrm{samp}}(0.01)=0.79$ discs, the event term $0.0133$, the TV
terms $0.032$ and $0.044$, the W$_1$ terms $0.24$ and $0.99$. \status{This
extension treats the grouping as fixed; the stopping rule that fills the share
makes it random, which we do not treat.} The anchored arm keeps the constants
above.
\end{lemma}
\begin{proof}
By A1(c)--(d), given $\mathcal F_t$ the pool is $n_0=(1-\lambda)M$ i.i.d.\ draws
from $\hat G_t$ and $n_1=\lambda M$ i.i.d.\ draws from $A(\mu_t)$, all
independent (discarding chains with $\sigma=0$ is rejection sampling, which
keeps the accepted draws i.i.d.\ with the conditional law). Since
$n_0/M=1-\lambda$, $\bar\phi(\hat\pi_t)$ is the average of $M$ independent
$[4,64]$-valued variables whose mean is exactly $\EE_{\pi_t}[\phi]$.
(a) Hoeffding's inequality. (b) The $D_s$ are martingale differences for
$(\mathcal F_s)$, each conditionally sub-Gaussian with variance proxy
$R^2/(4M)$ (Hoeffding's lemma); apply the Azuma--Hoeffding inequality to
$\sum_sw_sD_s$. (c) For each value $i$ of $\phi$,
$\Var(\hat\pi_t(i)\mid\mathcal F_t)=M^{-2}\big(n_0\nu_t(i)(1-\nu_t(i))+n_1a_t(i)(1-a_t(i))\big)\le\pi_t(i)/M$,
so $\EE|\hat\pi_t(i)-\pi_t(i)|\le\sqrt{\pi_t(i)/M}$ by Jensen, and
$\sum_i\sqrt{\pi_t(i)}\le\sqrt{61}$ by Cauchy--Schwarz. Replacing one draw
changes $\TV$ by at most $1/M$; McDiarmid's inequality gives the deviation.
For a single event apply Hoeffding to indicators. (d) On $\{4,\dots,64\}$,
$\Wone(\hat\pi_t,\pi_t)=\sum_{k=4}^{63}|\hat F(k)-F(k)|$ with $F,\hat F$ the
distribution functions; $\Var\hat F(k)=M^{-1}\big(F(k)-(1-\lambda)F_\nu(k)^2-\lambda F_a(k)^2\big)\le M^{-1}F(k)(1-F(k))\le1/(4M)$
by convexity, so each of the 60 terms has mean at most $1/(2\sqrt M)$.
Replacing one draw changes $\Wone$ by at most $R/M$; McDiarmid.
\end{proof}

\begin{lemma}[TV controls mean and W$_1$; \status{proved}]\label{lem:tv}
For laws $\nu,\nu'$ on $\{4,\dots,64\}$,
$|\EE_\nu\phi-\EE_{\nu'}\phi|\le\Wone(\nu,\nu')\le R\,\TV(\nu,\nu')=60\,\TV(\nu,\nu')$.
For laws on $S$, the TV distance of their $\phi$-marginals is at most theirs.
Hence $\TV(\nu_{t+1},\hat\pi_t)\le\eta$ implies mean and W$_1$ closeness with
$\varepsilon=60\eta$. If the refit's raw (ungated) sampling law $G'_{t+1}$
satisfies $\mathrm{KL}(\Pi_t\,\|\,G'_{t+1})\le\delta_{\mathrm{KL}}$ and
\texttt{board\_valid} rejects a share $\omega_{t+1}$ of its raw samples, then
$\TV(\hat G_{t+1},\Pi_t)\le\sqrt{\delta_{\mathrm{KL}}/2}+\omega_{t+1}$ (Pinsker).
\end{lemma}
\begin{proof}
$\phi$ is 1-Lipschitz, so the first inequality is Kantorovich--Rubinstein.
On the integers, $\Wone(\nu,\nu')=\sum_{k=4}^{63}|F_\nu(k)-F_{\nu'}(k)|$ and each of
the 60 terms is $|\nu(\phi\le k)-\nu'(\phi\le k)|\le\TV(\nu,\nu')$. Events of
the form $\{\phi\in B\}$ are events on $S$, so marginal TV is at most joint
TV. Pinsker: $\TV\le\sqrt{\mathrm{KL}/2}$. Conditioning $G'$ on the accepted
set $V$ moves it by exactly $\TV(G'(\cdot\mid V),G')=G'(V^c)=\omega$; triangle
inequality.
\end{proof}
\noindent The KL route is not observable: the training loss estimates
$H(\Pi_t)+\mathrm{KL}$, and the pool entropy $H(\Pi_t)$ is unknown.

\begin{lemma}[gain identity; \status{proved under A1(b)}]\label{lem:gain}
For a start $x\notin\Sterm$ and every realization with $\sigma\ge1$,
$\phi(X_\sigma)-\phi(x)=\sigma-\one_F(x)$. Consequently
$1-\one_F(x)\le\Delta(x)\le\min\{d-\one_F(x),\,64-\phi(x)\}$.
\end{lemma}
\begin{proof}
By A1(b) every accepted step places one disc, except a pass, which can occur
only as the first step from $x\in F$; at $x\in F$ the pass is the only legal
action, so $\sigma\ge1$ implies that the first step is the pass. The upper
bound $64-\phi(x)$ holds because $\phi\le64$.
\end{proof}

\begin{lemma}[exact decomposition; \status{proved under A1(c)}]\label{lem:decomp}
Let $\theta=\theta(\mu)<1$ and $\bar q=\EE_{\mu^\circ}[q]>0$. (i) The amplified states are
i.i.d.\ with law $A(\mu)$, and the starts of contributing chains have law $\mu_q$.
(ii) Exactly,
\begin{gather*}
\EE_{A(\mu)}[\phi]=\EE_\mu[\phi]+B(\mu)+\Gbar(\mu)-\kappa(\mu),\\
B(\mu)=\frac{\Cov_{\mu^\circ}(q,\phi)}{\EE_{\mu^\circ}[q]},\qquad
\Gbar(\mu)=\frac{\EE_{\mu^\circ}[q\Delta]}{\EE_{\mu^\circ}[q]},\\
\kappa(\mu)=\theta\big(\EE_{\mu^{\mathrm{term}}}[\phi]-\EE_{\mu^\circ}[\phi]\big)
\quad(\kappa:=0\text{ if }\theta=0):
\end{gather*}
the selection term $B$ is computed on the non-terminal starts, and the correction
$\kappa$ for discarding finished games as starts is subtracted separately. Moreover
$-\theta\,(\EE_{\mu^\circ}[\phi]-4)\le\kappa(\mu)\le\theta\,(64-\EE_{\mu^\circ}[\phi])\le60\,\theta$.
(iii) \emph{Terminal starts.} $A(\mu)=A(\mu^\circ)$, $B(\mu)=B(\mu^\circ)$,
$\Gbar(\mu)=\Gbar(\mu^\circ)$ and $\kappa(\mu^\circ)=0$. Equivalently, the covariance
over all starts (with $q=0$ on $\Sterm$) carries the terminal correction:
$\Cov_\mu(q,\phi)/\EE_\mu[q]=B(\mu)-\kappa(\mu)$.
(iv) Under A1(b), $0\le\Gbar(\mu)\le d$, and if $\mu(F)=0$,
$1\le\Gbar(\mu)\le\EE_{\mu_q}[\min\{d,64-\phi\}]\le d$.
\end{lemma}
\begin{proof}
(i) Starts are i.i.d.\ from $\mu^\circ$ and a chain contributes with probability
$q(X_0)$, so by Bayes $\PP(X_0=x\mid\sigma\ge1)=\mu^\circ(x)q(x)/\EE_{\mu^\circ}[q]=\mu_q(x)$,
the last equality because $q=0$ on $\Sterm$. Independence as in
Lemma~\ref{lem:pool}. (ii) Conditioning on $X_0$,
$\EE[\phi(X_\sigma)\mid\sigma\ge1]=\EE_{\mu_q}[\phi]+\EE_{\mu_q}[\Delta]$, with
$\EE_{\mu_q}[\phi]=\EE_{\mu^\circ}[q\phi]/\bar q=\EE_{\mu^\circ}[\phi]+B(\mu)$ and
$\EE_{\mu_q}[\Delta]=\Gbar(\mu)$; finally
$\EE_\mu[\phi]=(1-\theta)\EE_{\mu^\circ}[\phi]+\theta\EE_{\mu^{\mathrm{term}}}[\phi]$
gives $\EE_{\mu^\circ}[\phi]=\EE_\mu[\phi]-\kappa(\mu)$. The bounds on $\kappa$ use
$\EE_{\mu^{\mathrm{term}}}[\phi]\in[4,64]$ (a \texttt{board\_valid} terminal board
can have few discs). (iii) $(\mu^\circ)^\circ=\mu^\circ$ and $\theta(\mu^\circ)=0$ give
the first four identities. Since $q=0$ on $\Sterm$, $\EE_\mu[q\,\cdot\,]=(1-\theta)\EE_{\mu^\circ}[q\,\cdot\,]$,
so $\EE_\mu[q\phi]/\EE_\mu[q]=\EE_{\mu^\circ}[\phi]+B(\mu)$; subtracting $\EE_\mu[\phi]$
and using (ii) gives $\Cov_\mu(q,\phi)/\EE_\mu[q]=B(\mu)-\kappa(\mu)$.
(iv) Average Lemma~\ref{lem:gain} over $\mu_q$.
\end{proof}

\begin{lemma}[bounds on the selection term; \status{proved}]\label{lem:B}
With $\bar q=\EE_{\mu^\circ}[q]$ and $\psi_\mu(k):=\EE_{\mu^\circ}[q\mid\phi=k]$:
\begin{enumerate}
\item[(a)] (Cauchy--Schwarz) $|B(\mu)|\le\sd_{\mu^\circ}(\phi)\sqrt{(1-\bar q)/\bar q}\le30\sqrt{(1-\bar q)/\bar q}$.
\item[(b)] (Chebyshev) $\Cov_{\mu^\circ}(q,\phi)=\Cov_{\mu^\circ}(\psi_\mu(\phi),\phi)$; if $\psi_\mu$ is
non-decreasing then $B(\mu)\ge0$, if non-increasing then $B(\mu)\le0$.
\end{enumerate}
\end{lemma}
\begin{proof}
All moments are under $\mu^\circ$. (a) $|\Cov(q,\phi)|\le\sd(q)\sd(\phi)$; $q\in[0,1]$
gives $q^2\le q$, so $\Var(q)\le\bar q(1-\bar q)$; $\sd(\phi)\le R/2=30$ (Popoviciu).
(b) Tower property; then Chebyshev's association inequality: two non-decreasing
functions of one random variable are non-negatively correlated.
\end{proof}

\subsection{Unanchored amplification: temporal drift}\label{app:unanchored}\label{app:T-unanchored}

In the unanchored arm $\mu_t=\hat G_t$. Write
$\theta_t=\theta(\hat G_t)$, $\bar q_t=\EE_{\hat G_t^\circ}[q]$,
$B_t=B(\hat G_t)$, $\kappa_t=\kappa(\hat G_t)$ and $\Gbar_t=\Gbar(\hat G_t)$ (Lemma~\ref{lem:decomp}: $B_t$ and
$\Gbar_t$ are computed on the non-terminal samples $\hat G_t^\circ$).

\begin{proposition}[unanchored drift]\label{prop:drift}
\begin{enumerate}
\item[(a)] \status{proved under A1} Exactly,
\begin{gather*}
\EE_{\Pi_t}[\phi]-m_t=\lambda\big(\Gbar_t+B_t-\kappa_t\big),\\
1\le\Gbar_t\le\EE_{(\hat G_t^\circ)_q}[\min\{d,64-\phi\}]\le d .
\end{gather*}
\item[(b)] \status{proved under A1, A2} Exactly,
$m_{t+1}-m_t=\lambda(\Gbar_t+B_t-\kappa_t)+e_t+D_t$ with
$|e_t|\le\varepsilon_{\mathrm{fit}}$ and $D_t$ as in Lemma~\ref{lem:pool}.
With probability $\ge1-\delta$,
$\big|m_{t+1}-m_t-\lambda(\Gbar_t+B_t-\kappa_t)\big|\le\varepsilon_{\mathrm{fit}}+\varepsilon_{\mathrm{samp}}(\delta)$.
\item[(c)] \status{proved under A1, A2} Over $t$ rounds, with probability $\ge1-\delta$,
\begin{multline*}
m_t-m_0\ \ge\ \lambda\sum_{s<t}\big(\Gbar_s+B_s-\kappa_s\big)\\
-t\,\varepsilon_{\mathrm{fit}}-R\sqrt{t\ln(1/\delta)/(2M)} ,
\end{multline*}
and symmetrically from above with $\Gbar_s\le d$. The injected term and the
refit term $t\,\varepsilon_{\mathrm{fit}}$ both grow linearly in $t$, so the bound
certifies drift over a window only if the injected drift per round exceeds
$\varepsilon_{\mathrm{fit}}$; the sampling term grows only like $\sqrt t$ ($3.7$
discs for $t=50$, $\delta=0.01$; $5.3$ with the shared draws of the unanchored
arms, Lemma~\ref{lem:pool}).
\item[(d)] \emph{When drift is guaranteed.} With probability $\ge1-\delta$ the
mean increases in round $t$ whenever
\[
\Gbar_t+B_t-\kappa_t>\big(\varepsilon_{\mathrm{fit}}+\varepsilon_{\mathrm{samp}}(\delta)\big)/\lambda ,
\]
for which $1+B_t-\kappa_t>2(\varepsilon_{\mathrm{fit}}+\varepsilon_{\mathrm{samp}}(\delta))$
suffices. The bound is conservative per round ($\varepsilon_{\mathrm{samp}}(0.01)=0.56$,
$0.79$ with shared draws, uses only the range of $\phi$); (c) is the robust statement.
\item[(e)] \emph{No rejections (random legal moves).} If $q\equiv1$ on
$S\setminus\Sterm$ then $B_t=0$, and (d) holds whenever
$\Gbar_t>\kappa_t+2(\varepsilon_{\mathrm{fit}}+\varepsilon_{\mathrm{samp}}(\delta))$.
\item[(f)] \emph{With rejections (learned $T$).} A1--A2 do not fix the sign of
$B_t$. $B_t\ge0$ if $\psi_t(k)=\EE_{\hat G_t^\circ}[q\mid\phi=k]$ is
non-decreasing (Lemma~\ref{lem:B}(b)); otherwise only
$|B_t|\le\sd_{\hat G_t^\circ}(\phi)\sqrt{(1-\bar q_t)/\bar q_t}$ is available,
and drift is guaranteed only with the measured $B_t$.
\end{enumerate}
\end{proposition}
\begin{proof}
(a) By \eqref{eq:pool},
$\EE_{\Pi_t}[\phi]=(1-\lambda)m_t+\lambda\EE_{A(\hat G_t)}[\phi]$, and by
Lemma~\ref{lem:decomp}(ii),
$\EE_{A(\hat G_t)}[\phi]=m_t+B_t+\Gbar_t-\kappa_t$. Generated boards are never
in $F$ (A1(b)), so Lemma~\ref{lem:decomp}(iv) gives the bounds on $\Gbar_t$.
(b) $m_{t+1}-m_t=(m_{t+1}-\bar\phi(\hat\pi_t))+(\bar\phi(\hat\pi_t)-\EE_{\Pi_t}[\phi])+(\EE_{\Pi_t}[\phi]-m_t)$;
the first term is $e_t$, bounded by A2 and Lemma~\ref{lem:tv}, the second is
$D_t$; Lemma~\ref{lem:pool}(a). (c) Sum (b) over $s<t$; $\sum_se_s\ge-t\varepsilon_{\mathrm{fit}}$;
Lemma~\ref{lem:pool}(b), one-sided, with $w_s=1$. (d) Rearrange (b);
$\Gbar_t\ge1$. (e) $q$ is constant on the support of $\hat G_t^\circ$, so
$\Cov=0$. (f) Lemma~\ref{lem:B}.
\end{proof}

\noindent\emph{At the measured constants} \status{empirical, post hoc}. Parts
(b)--(e) certify no drift in either arm. After round 9, $\Gbar_t+B_t-\kappa_t$ was
$2.31+0.31-1.25=1.37$ discs for the learned $T$ and $2.89-1.60=1.29$ for random
moves (Table~\ref{tab:measured}), while (d)--(e) need more than
$2(\varepsilon_{\mathrm{fit}}+\varepsilon_{\mathrm{samp}}(0.01))$, which is $6.1$
and $8.0$ with $\varepsilon_{\mathrm{fit}}=60\eta_{\mathrm{fit}}$ ($\eta_{\mathrm{fit}}=0.038$,
$0.053$) and still $2.9$ and $3.7$ with the measured mean%
absolute refit errors ($0.64$, $1.05$); (c) fails likewise. The drift is
therefore \emph{measured} ($m_t$ rose from $35.49$ to $62.01$ and $63.25$), and%
(a) matches every realized pool's excess within $0.09$ discs. For the learned%
$T$, $\bar q_t=0.74$--$0.81$ gives only $|B_t|\le14.5$--$17.8$ (Lemma~\ref{lem:B}(a));%
the exact $B_t$ (from $q(x)=\sum_m p_T(m\mid x)\,p_T(\mathrm{board}(x,m)\mid x,m)$
over legal moves) was small and positive in all 14 seed-rounds, and $\kappa_t$%
was four to ten times larger.%

\begin{corollary}[Markov bound on early-phase mass; \status{proved}]\label{cor:markov}
For every $t$ and $c<64$, $\hat G_t(\phi<c)\le(64-m_t)/(64-c)$. For the opening
($c=24$) the bound is $(64-m_t)/40$; for opening and middle game ($c=44$),
$(64-m_t)/20$. Combined with Proposition~\ref{prop:drift}(c),
with probability $\ge1-\delta$,
\status{under A1, A2}
\begin{multline*}
\hat G_t(\phi<44)\le\frac{1}{20}\Big(64-m_0\\
-\lambda\sum_{s<t}(\Gbar_s+B_s-\kappa_s)\\
+t\,\varepsilon_{\mathrm{fit}}+R\sqrt{t\ln(1/\delta)/(2M)}\Big).
\end{multline*}
\end{corollary}
\begin{proof}
Markov's inequality for the non-negative variable $64-\phi$:
$\hat G_t(\phi<c)\le\hat G_t(64-\phi\ge64-c)\le\EE_{\hat G_t}[64-\phi]/(64-c)$.
Insert the lower bound on $m_t$.
\end{proof}
\noindent\emph{Plug-in} (post hoc, descriptive). At the start of round 59 the
corollary bounds the mass below 44 discs by $0.10$ (learned $T$) and $0.04$%
(random); the measured end-phase shares (Table~\ref{tab:measured}) show it is a
bridge from a mean bound to a phase bound, not a sharp estimate.

\begin{remark}[idealized time course; \status{proved for the idealization only}]\label{rem:ideal}
Suppose (i) the refit is exact for the full law ($\hat G_{t+1}=\Pi_t$); (ii) there
are no rejections, $q\equiv1$ on $S\setminus\Sterm$; and (iii) terminal starts
are kept and contributed unchanged (unlike the study, which discards them).
Then the amplification is the \emph{stochastic} kernel $K_{\mathrm{term}}$
stopped at $\Sterm$ ($d$ steps of $K$, each terminal state absorbing),
$\hat G_{t+1}=\hat G_t\big((1-\lambda)I+\lambda K_{\mathrm{term}}^d\big)$ is
linear, and with $N_t\sim\mathrm{Bin}(t,\lambda)$
\[
\hat G_t\big(\{x\notin\Sterm:\phi(x)<c\}\big)\le\PP\big(4+d\,N_t<c\big).
\]
For $c=44$, $d=3$, $\lambda=\tfrac12$ this is $\PP(N_t\le13)=0.29$, $0.019$ and
$4.7\times10^{-4}$ at $t=30,40,50$.
\emph{Proof.} By the linear recursion a sample's lineage makes one move of
$K_{\mathrm{term}}^d$ in each round with probability $\lambda$, independently, so
it has made $N_t$ moves by round $t$. A lineage that is non-terminal after
$N_t$ moves never met $\Sterm$, so by A1(b) (generator starts are never in $F$)
each move added exactly $d$ discs and $\phi=\phi(X_0)+dN_t\ge4+dN_t$; it lies
below $c$ only if $4+dN_t<c$. The bound covers non-terminal mass only (a lineage
can stop in $\Sterm$ below $c$). With rejections, discarded terminal starts and
refilling, as in the study, the dynamics are non-linear and the curve is a
reference, not a bound.
\end{remark}

\subsection{Anchored amplification: bounded shift}\label{app:anchored}\label{app:T-anchored}

In the anchored arm $\mu_t=P$. Anchors are drawn afresh from the fixed law
$P$ in every round and $K$ is fixed (A1(a)), so $A(P)$ and $a^\star$ do not
depend on $t$, with or without rejections. Define the shift
\[
s^\star:=\EE_{a^\star}[\phi]-\EE_P[\phi]=\Gbar(P)+B(P)-\kappa(P),
\]
with $0\le\Gbar(P)\le d$,
where $\Gbar(P)$ counts the zero gain of an accepted pass at a forced-pass
anchor (Lemmas~\ref{lem:gain}, \ref{lem:decomp}).

\begin{proposition}[anchored contraction]\label{prop:anchor}
\begin{enumerate}
\item[(a)] \status{proved under A1} $\pi_t=(1-\lambda)\nu_t+\lambda a^\star$ and
$\Wone(\pi_t,a^\star)\le(1-\lambda)\,\Wone(\nu_t,a^\star)$.
\item[(b)] \status{proved under A1, A2} On the event that
Lemma~\ref{lem:pool}(d) holds in each of the first $t$ rounds (probability $\ge1-t\delta$),
with $\varepsilon_W:=\varepsilon_{\mathrm{fit}}+\varepsilon^W_{\mathrm{samp}}(\delta)$,
\begin{multline*}
\Wone(\nu_t,a^\star)\le(1-\lambda)^t\,\Wone(\nu_0,a^\star)\\
+\frac{\varepsilon_W}{\lambda}\big(1-(1-\lambda)^t\big).
\end{multline*}
\item[(c)] \status{proved under A1, A2} \emph{Mean shift.} For each $t$, with
probability $\ge1-\delta$,
\begin{multline*}
\big|m_t-\EE_P[\phi]-s^\star\big|\le(1-\lambda)^t\big|m_0-\EE_P[\phi]-s^\star\big|\\
+\frac{\varepsilon_{\mathrm{fit}}}{\lambda}+R\sqrt{\frac{\ln(2/\delta)}{2M\,(1-(1-\lambda)^2)}} ,
\end{multline*}
the last term being $0.65$ discs for $\lambda=\tfrac12$, $M=30{,}000$,
$\delta=0.01$. The limit is $\EE_P[\phi]+s^\star$; the transient decays as
$2^{-t}$.
\item[(d)] \status{proved} If the refit is exact for the full law
($\hat G_{t+1}=\Pi_t$), then $\hat G_t-A(P)=(1-\lambda)^t\big(\hat G_0-A(P)\big)$.
\end{enumerate}
Anchoring does not remove the shift $s^\star$; it stops it from compounding.
\end{proposition}
\begin{proof}
(a) \eqref{eq:pool} with $a_t=a^\star$. W$_1$ is jointly convex: mixing an
optimal coupling of $(\nu_t,a^\star)$ with weight $1-\lambda$ and the identity
coupling of $(a^\star,a^\star)$ with weight $\lambda$ couples $\pi_t$ with
$a^\star$ at cost $(1-\lambda)\Wone(\nu_t,a^\star)$.
(b) Triangle inequality:
$\Wone(\nu_{t+1},a^\star)\le\Wone(\nu_{t+1},\hat\pi_t)+\Wone(\hat\pi_t,\pi_t)+\Wone(\pi_t,a^\star)\le\varepsilon_W+(1-\lambda)\Wone(\nu_t,a^\star)$
by A2, Lemma~\ref{lem:tv}, Lemma~\ref{lem:pool}(d) and (a); iterate and sum the
geometric series.
(c) As in Proposition~\ref{prop:drift}(b),
$m_{t+1}=(1-\lambda)m_t+\lambda\EE_{a^\star}[\phi]+e_t+D_t$ with
$|e_t|\le\varepsilon_{\mathrm{fit}}$. With $x_t=m_t-\EE_{a^\star}[\phi]$,
$x_t=(1-\lambda)^tx_0+\sum_{s<t}(1-\lambda)^{t-1-s}(e_s+D_s)$. The $e$-part is
at most $\varepsilon_{\mathrm{fit}}/\lambda$; for the $D$-part apply
Lemma~\ref{lem:pool}(b) with $w_s=(1-\lambda)^{t-1-s}$,
$\sum_sw_s^2\le1/(1-(1-\lambda)^2)$.
(d) Subtract $A(P)$ from $\hat G_{t+1}=(1-\lambda)\hat G_t+\lambda A(P)$.
\end{proof}
\noindent\emph{Plug-in} \status{empirical, post hoc}. Anchors are never terminal,%
so $\kappa(P)=0$, and $s^\star=\Gbar(P)+B(P)=1.71$ discs (seeds $1.53$--$1.87$);%
the anchored generator's mean exceeded $\EE_P[\phi]$ by $1.99$, $2.36$ and $2.07$
discs at the starts of rounds 10, 30 and 59 (Table~\ref{tab:measured}).%

\begin{corollary}[anchoring keeps early-phase mass]\label{cor:anchor}
Let $c$ be a disc threshold and $E=\{\phi<c\}$.
\begin{enumerate}
\item[(a)] \status{proved under A1} In every round,
$\pi_t(E)\ge\lambda\,a^\star(E)\ge\lambda\,P_q(\phi<c-d)$.
\item[(b)] \status{proved under A1, A2} With probability $\ge1-\delta$,
$\nu_{t+1}(E)\ge\lambda\,P_q(\phi<c-d)-\eta_{\mathrm{fit}}-\sqrt{\ln(2/\delta)/(2M)}$.
\item[(c)] \status{proved under A1, A2} With probability $\ge1-\delta$, for each $t$,
\begin{multline*}
|\nu_t(E)-a^\star(E)|\le(1-\lambda)^t|\nu_0(E)-a^\star(E)|\\
+\frac{\eta_{\mathrm{fit}}}{\lambda}+\sqrt{\frac{\ln(2/\delta)}{2M(1-(1-\lambda)^2)}},
\end{multline*}
so, once the transient $2^{-t}$ is negligible, $\nu_t(E)\ge P_q(\phi<c-d)-2\eta_{\mathrm{fit}}-0.011$
with probability $\ge0.99$ for each such $t$ ($\lambda=\tfrac12$, $\delta=0.01$).
\end{enumerate}
\end{corollary}
\begin{proof}
(a) Contributing chains start from $P_q$ (Lemma~\ref{lem:decomp}(i)) and gain
at most $d$ discs (Lemma~\ref{lem:gain}; a pass gains none), so a start with
$\phi<c-d$ contributes a state with $\phi<c$:
$a^\star(E)\ge P_q(\phi<c-d)$; the own share contributes
$(1-\lambda)\nu_t(E)\ge0$. (b) A2 bounds $|\nu_{t+1}(E)-\hat\pi_t(E)|$ by
$\eta_{\mathrm{fit}}$; Lemma~\ref{lem:pool}(c) bounds
$|\hat\pi_t(E)-\pi_t(E)|$. (c) The recursion of
Proposition~\ref{prop:anchor}(c) applied to $\nu_t(E)$, with indicator
variables (range 1) in Lemma~\ref{lem:pool}(b).
\end{proof}
\noindent\emph{Plug-in} (post hoc). With the seed minima $P_q(\phi<21)=0.288$,%
$P_q(\phi<41)=0.597$ and $\eta_{\mathrm{fit}}=0.054$, part (c) guarantees after%
the transient at least $0.288-0.108-0.011=0.169$ (opening) and
$0.597-0.119=0.478$ (below 44 discs), each w.p.\ $\ge0.99$; the generator of $T$
on real states kept $0.312$ and $0.625$ in rounds 50--59 (Table~\ref{tab:measured}).%

\begin{remark}[other arms as special cases; \status{proved under A1, A2}]\label{rem:special}
The proofs of Proposition~\ref{prop:anchor} and Corollary~\ref{cor:anchor} use
only that the second half of the pool has a fixed law. \emph{Replay}
(real seed positions inserted directly): replace $A(P)$ by $P$; then
$s^\star=0$, and Corollary~\ref{cor:anchor} holds with $d=0$ and $P_q$ replaced
by $P$. \emph{Frozen $G_0$} (gated samples of the round-0 generator): replace
$A(P)$ by $\hat G_0$, so $\nu_t$ stays within $\varepsilon_W/\lambda$ of
$\nu_0$. \emph{$G$ alone} ($\lambda=0$): no contraction;
$m_t-m_0=\sum_{s<t}(e_s+D_s)$ can wander by up to $t\varepsilon_{\mathrm{fit}}$
plus a $\sqrt t$ sampling term. \emph{Empirical} \status{empirical} (post hoc, descriptive): the three
arms with a fixed second half ($T$ on real states, Replay, Frozen $G_0$) kept an
end-phase share of $0.331$--$0.378$ in rounds 50--59 and a disc-count
TV distance to the reference of $0.198$--$0.233$. Shuffled $T$ behaved alike%
($0.376$, $0.241$): its outputs are independent of the input (official validity%
check) and its chains are gated by \texttt{board\_valid} only, so it is%
approximately, not exactly, such an arm (A1(b) does not apply to it); $G$ alone
had end-phase seed range $0.171$--$0.593$ and its TV distance rose from $0.190$
to $0.336$, consistent with no restoring force.%
\end{remark}

\begin{remark}[inertial refit; \status{proved}]\label{rem:inertia}
Continued training may move $G$ only part of the way to the new pool. If A2 is
replaced by
$\TV\big(\nu_{t+1},(1-\rho)\nu_t+\rho\hat\pi_t\big)\le\eta_{\mathrm{fit}}$
for some $\rho\in(0,1]$, then Proposition~\ref{prop:drift}(b)--(c) hold
(part (a), an identity for the pool, is unchanged) with
the injected term $\lambda(\cdot)$ replaced by $\rho\lambda(\cdot)$ and the
sampling term multiplied by $\rho$, and Proposition~\ref{prop:anchor} and
Corollary~\ref{cor:anchor} hold with contraction factor $1-\rho\lambda$, the
refit terms $\varepsilon_{\mathrm{fit}}/\lambda$ and $\eta_{\mathrm{fit}}/\lambda$
replaced by $\varepsilon_{\mathrm{fit}}/(\rho\lambda)$ and
$\eta_{\mathrm{fit}}/(\rho\lambda)$, and the sampling terms recomputed with weights
$\rho(1-\rho\lambda)^{t-1-s}$; the limits are unchanged. \emph{Proof:} $(1-\rho)\nu_t+\rho\pi_t=(1-\rho\lambda)\nu_t+\rho\lambda a_t$;
repeat the proofs. Consequence: a measured drift below the injected rate
cannot, with the current logs, separate inertia ($\rho<1$) from a systematic
refit error.
\end{remark}

\subsection{Measured values (post hoc)}\label{app:measured}\label{app:T-measured}

All values are post hoc, descriptive, from inference only, and means over%
seeds 5--11; ``after round $r$'' is $G$ after the refit of round $r$.

\begin{table*}[t]
\centering\footnotesize
\setlength{\tabcolsep}{3pt}
\caption{Measured quantities of Propositions~\ref{prop:drift}--\ref{prop:anchor}
(post hoc). The anchored $m_t$ is
$\EE_P[\phi]$ plus the measured offset; $m_t$ at round 1 is that of the shared
$G_0$ (gated samples, Frozen $G_0$ pools). Phase shares use raw samples of $G$.}
\label{tab:measured}\label{tab:T-measured}
\begin{tabular}{@{}p{0.30\textwidth}p{0.22\textwidth}p{0.22\textwidth}p{0.20\textwidth}@{}}
\toprule
quantity & $T$ on $G$'s boards (learned $T$) & Random $T$ (random moves) & $T$ on real states (anchored $T$)\\
\midrule
$m_t$, start of round 1 / 10 / 30 / 59 ($G$ after round 0 / 9 / 29 / 58) & 35.49 / 42.70 / 54.87 / 62.01 & 35.49 / 45.53 / 57.69 / 63.25 & 35.49 / 35.98 / 36.34 / 36.05\\ %
$\Gbar_t$, pools of rounds 10 / 30 / 59 & 2.31 / 2.25 / -- & 2.89 / 2.67 / 1.94 & $\Gbar(P)=2.46$\\ %
$B_t$ after round 9 / 29 & $+0.31$ / $+0.17$ & 0 ($q\equiv1$) & $B(P)=-0.75$\\ %
$\theta_t$ after round 9 / 29 / 58 & 0.061 / 0.171 / 0.490 & 0.085 / 0.253 / 0.739 & 0.047 / 0.049 / 0.049\\ %
$\kappa_t$ after round 9 / 29 / 58 & 1.25 / 1.69 / 1.70 & 1.60 / 1.76 / 1.83 & 1.36 / 1.42 / 1.44\\ %
pool excess, measured vs.\ $\lambda(\Gbar_t+B_t-\kappa_t)$, pools of rounds 10 / 30 & 0.707 vs.\ 0.686 / 0.369 vs.\ 0.364 & 0.645 vs.\ 0.648 / 0.453 vs.\ 0.455 & --\\ %
mean $m_t$ increase per refit, rounds 0--9 / 9--29 / 29--58 & 0.80 / 0.61 / 0.25 & 1.12 / 0.61 / 0.19 & --\\ %
$\EE_P[\phi]$, $s^\star$, $\EE_P[\phi]+s^\star$ & -- & -- & 33.98, 1.71, 35.70\\ %
$P_q(\phi<21)$, $P_q(\phi<41)$ & -- & -- & 0.29--0.31, 0.60--0.62\\ %
$\eta_{\mathrm{fit}}$, $G$ after round 10 / 30 / 59 vs.\ pools of rounds 10 / 30 / 59 (A2) & 0.038 / 0.035 / 0.020 & 0.053 / 0.031 / 0.021 & 0.054 / 0.046 / 0.035\\ %
signed refit error $e_t=m_{t+1}-\bar\phi(\hat\pi_t)$, same pairs & $-0.18$ / $-0.26$ / $+0.01$ & $+0.04$ / $+0.00$ / $-0.01$ & $+0.34$ / $+0.12$ / $-0.20$\\ %
share of $G$'s mass, rounds 50--59: end phase ($\phi\ge44$); for the anchored arm also opening / below 44 discs & 0.999 & 1.000 & 0.375; 0.312 / 0.625\\ %
\bottomrule
\end{tabular}
\end{table*}

\subsection{Stationary kernels}\label{app:stationary}\label{app:T-stationary}

\begin{remark}[what a stationary kernel would and would not give]\label{rem:stationary}
The study's chains use \emph{gate semantics}: a rejection ends the chain, the
contributed state is $X_\sigma$ given $\sigma\ge1$, and starts are selected
by $q$. \emph{Metropolis--Hastings (MH) semantics} differ: a rejected proposal
is a self-loop, the chain always runs $d$ steps, and the $d$-step law is
$\mu K'^d$ for a \emph{stochastic} kernel $K'$; MH rejections are a
correction that implements a target law, not a validity check. Items (i)--(iv)
concern MH semantics only.
\begin{enumerate}
\item[(i)] \status{proved} If $PK'=P$, the anchored amplified law is
$PK'^d=P$: zero shift.
\item[(ii)] \status{proved} If moreover $K'$ is irreducible and aperiodic on
$\operatorname{supp}P$ and $\operatorname{supp}\hat G_0\subseteq\operatorname{supp}P$,
unanchored amplification with exact full-law refits,
$\hat G_{t+1}=\hat G_tQ$ with $Q=(1-\lambda)I+\lambda K'^d$, converges to $P$ in
total variation. ($PK'=P$ makes $\operatorname{supp}P$ closed; $K'$ is
primitive on it, so $K'^d$ is irreducible, and $Q$ is aperiodic because
$Q(x,x)\ge1-\lambda$.)
\item[(iii)] \status{proved} If $PK'=P$ and, instead of exact refits,
$\TV(\hat G_{t+1},\hat G_tQ)\le\eta$ \emph{for the full law}, and the Dobrushin
coefficient of $Q^n$ is at most $1-\beta$, then
$\limsup_t\TV(\hat G_t,P)\le n\eta/\beta$. (Errors propagate
non-expansively, $\TV(\hat G_{t+n},\hat G_tQ^n)\le n\eta$, and
$\TV(\hat G_tQ^n,P)\le(1-\beta)\TV(\hat G_t,P)$; apply this along each residue
class of $t$ modulo $n$.) The disc-count form of A2 does not suffice here.
\item[(iv)] \status{proved} If every step of $K'$ weakly increases $\phi$, then
$PK'=P$ forces $K'(x,\{\phi>\phi(x)\})=0$ for $P$-almost every $x$: a
$P$-invariant kernel of this kind places no disc from any state in
$\operatorname{supp}P$. (Since $K'\phi-\phi\ge0$ pointwise and
$\EE_P[K'\phi-\phi]=\EE_{PK'}[\phi]-\EE_P[\phi]=0$.) Preserving $P$ therefore
requires a mechanism that compensates for the forward flow, such as backward
transitions with an acceptance correction, which needs $P$'s density ratios.
\item[(v)] \emph{Not shown.} None of (i)--(iii) transfers to gate semantics:
even if $\Kstop$ were the restriction of a $P$-invariant kernel, the selection
by $q$ and the stop at the first rejection change the amplified law. Backward
transitions, and (in an exploratory arm) reweighting by game phase, were tested
in the pre-registered bidirectional extension; its results are reported in the paper.
\end{enumerate}
\end{remark}

\begin{conjecture}[\status{conjecture}]\label{conj:stationary}
For a realistic refit, an approximately $P$-invariant transition kernel removes
temporal drift without anchors and yields per-phase coverage at least that of
the generator alone. Evidence: the toy model only (no rejections, exact $P$,
MH semantics), where the first part holds and the second holds only partly
(coverage $0.67$ in every phase, between the generator alone and the anchored
arms; Table~\ref{tab:toy}).
\end{conjecture}

\subsection{Reversible amplification (the reversible extension, exploratory)}\label{app:reversible}\label{app:T-reversible}

Pairing the forward and backward kernels of the \emph{same} game set
compensates for the forward flow (Remark~\ref{rem:stationary}(iv)) without
density ratios or acceptance corrections.

\paragraph{Setting.} A position is $s=(x,f)$: a board $x$ and the side $f$ to
move ($f=0$ if neither side can move). Passes are absorbed: after a move by $m$
the side to move is the opponent if it can move, else $m$, else $0$,%
so every step places one disc. A
\emph{game set} is a finite list of paths $s_0s_1\cdots s_T$ in a finite set
$S$. Write $c(s)$ for the number of visits of $s$, $V=\sum_s c(s)$,
$\pi(s)=c(s)/V$, $N(s,s')$ for the number of steps $s\to s'$, and $e(s)$,
$b(s)$ for the number of paths that end, respectively begin, at $s$. On
$S_\pi=\operatorname{supp}\pi$ define
\begin{gather*}
F(s,s')=\frac{N(s,s')+e(s)\one\{s'=s\}}{c(s)},\\
R(s,s')=\frac{N(s',s)+b(s)\one\{s'=s\}}{c(s)},\\
K=\tfrac12F+\tfrac12R .
\end{gather*}
$F$ is the empirical forward kernel, which stays where paths end; $R$ is the empirical
backward kernel, which stays where paths begin.

\begin{proposition}[reversible amplification]\label{prop:reversible}
\status{proved}
\begin{enumerate}
\item[(a)] $F$, $R$ and $K$ are stochastic on $S_\pi$.
\item[(b)] $K$ satisfies detailed balance with respect to $\pi$:
$\pi(s)K(s,s')=\pi(s')K(s',s)$ for all $s,s'\in S_\pi$. Hence $\pi K=\pi$.
\item[(c)] If the game set consists of complete Othello games (each starts at
the initial position $s_\ast$ and ends at a state with $f=0$), then $F(s,s)=1$
if $f=0$ and $F(s,s)=0$ otherwise, and $R(s,s)=1$ if $s=s_\ast$ and $R(s,s)=0$
otherwise. So the boundary proposals that stay are exactly the forward proposals
at game-over states and the backward proposals at the initial position.
\item[(d)] Under (c), $K$ is irreducible and aperiodic on $S_\pi$. Hence $\pi$
is its unique stationary law, and $\mu K^n\to\pi$ for every $\mu$ on $S_\pi$.
The idealized loop with exact full-law refits,
$\hat G_{t+1}=\hat G_t Q$ with $Q=(1-\lambda)I+\lambda K^d$, $\lambda\in(0,1]$,
$d\ge1$, converges to $\pi$ in total variation from every $\hat G_0$ on
$S_\pi$.
\end{enumerate}
\end{proposition}

\begin{proof}
(a) Every visit of $s$ is either followed by exactly one step or is the last
state of its path, so $\sum_{s'}N(s,s')+e(s)=c(s)$. Likewise every visit is
either preceded by exactly one step or is the first state of its path, so
$\sum_{s'}N(s',s)+b(s)=c(s)$. $K$ is an average of two stochastic kernels.
(b) For $s\ne s'$: $\pi(s)F(s,s')=N(s,s')/V=\pi(s')R(s',s)$. Hence
$\pi(s)K(s,s')=\bigl(N(s,s')+N(s',s)\bigr)/(2V)$, which is symmetric in
$(s,s')$. Summing detailed balance over $s$ gives
$(\pi K)(s')=\sum_s\pi(s')K(s',s)=\pi(s')$.
(c) Each step adds one disc. So $N(s,s)=0$, no state repeats within a game, and
$s_\ast$ (four discs) is never reached by a step. A complete game ends exactly
when neither side can move, so $e(s)=c(s)$ if $f=0$ and $e(s)=0$ otherwise.
Every game begins at $s_\ast$, so $b(s_\ast)=c(s_\ast)$ and $b(s)=0$ for
$s\ne s_\ast$.
(d) Every $s\in S_\pi$ lies on a path from $s_\ast$. Along that path
$K(u,v)\ge\frac12F(u,v)>0$ and $K(v,u)\ge\frac12R(v,u)>0$, so $s$ and $s_\ast$
communicate and $K$ is irreducible on $S_\pi$. It is aperiodic because
$K(s_\ast,s_\ast)=\frac12R(s_\ast,s_\ast)=\frac12$. A finite, irreducible,
aperiodic chain has a unique stationary law, and $\mu K^n$ converges to it.
For the loop, $K$ is primitive, so $K^d$ is primitive. Moreover
$\pi Q=\pi$ and $Q(s,s)\ge1-\lambda$, so $Q$ is primitive (for $\lambda=1$,
$Q=K^d$), and $\hat G_0Q^t\to\pi$. This is Remark~\ref{rem:stationary}(ii)
with $K'=K$.
\end{proof}

\begin{lemma}[stationary law under kernel error]\label{lem:perturb}
\status{proved} Let $K$, $\hat K$ be stochastic kernels on a finite set with
$\pi K=\pi$ and $\hat\pi\hat K=\hat\pi$. Write
$\varepsilon=\max_{s:\hat\pi(s)>0}\TV(\hat K(s,\cdot),K(s,\cdot))$ and let
$\delta(\cdot)$ be the Dobrushin coefficient. If $\delta(K^N)\to0$, then
\[
\begin{aligned}
\|\hat\pi-\pi\|_1&\le\sum_{n\ge0}\bigl\|\hat\pi(\hat K-K)K^n\bigr\|_1\\
&\le2\varepsilon\sum_{n\ge0}\delta(K^n).
\end{aligned}
\]
\end{lemma}

\begin{proof}
$\hat\pi-\pi=\hat\pi\hat K-\pi K=\hat\pi(\hat K-K)+(\hat\pi-\pi)K$. Iterating
$N$ times gives
$\hat\pi-\pi=\sum_{n<N}\hat\pi(\hat K-K)K^n+(\hat\pi-\pi)K^N$. Each signed
measure here has total mass $0$, and for such a measure $\nu$,
$\|\nu K^n\|_1\le\delta(K^n)\|\nu\|_1$. Moreover
$\|\hat\pi(\hat K-K)\|_1\le2\varepsilon$, and the last term vanishes as
$N\to\infty$.
\end{proof}

\begin{remark}[what breaks Proposition~\ref{prop:reversible} in the loop of the reversible extension]
\label{rem:reversible-breaks}
\begin{enumerate}
\item[(i)] \emph{Learned-kernel error.} The reversible extension does not run $F$ and $R$. It runs
$\hat F$, which samples $T$'s move distribution renormalised over the legal
moves and lets the engine apply the move, and $\hat R$, which samples from the
softmax of $T_b$'s exact log-probabilities over the engine's predecessor set.
Both are trained on the seed games, but they are not the empirical kernels on
$S_\pi$, and off $S_\pi$ they extrapolate. Two further differences: $\hat R$
normalises $T_b$'s probabilities \emph{conditional on the mover} across both
movers' candidates, whereas $R$ weights them by joint counts (this matters only
where the opponent of $f$ cannot move); and $\hat R$ stays only where the engine
finds no predecessor at all (every 4-disc board, under the centre rule), not
where the game set happens to have none. Lemma~\ref{lem:perturb} bounds the
resulting shift of the stationary law by $\varepsilon$ and the mixing of $K$;
neither is measured. In general $\hat K$ is not reversible with respect to
$\pi$ (toy check below).
\item[(ii)] \emph{The refit.} $G$ is refit each round to
$(1-\lambda)\hat G_t+\lambda\hat G_t\hat K^d$ with error. Suppose the full-law
error is at most $\eta$, and $\hat Q=(1-\lambda)I+\lambda\hat K^d$ has a stationary
law $\hat\pi$ and Dobrushin coefficient of $\hat Q^n$ at most $1-\beta$. Then
Remark~\ref{rem:stationary}(iii), applied to $\hat\pi$, gives
$\limsup_t\TV(\hat G_t,\hat\pi)\le n\eta/\beta$, and
Lemma~\ref{lem:perturb} bounds $\TV(\hat\pi,\pi)$. A2 is measured only in
disc-count form (Section~\ref{app:measured}), which is not enough.
\item[(iii)] \emph{States versus boards.} $G$ samples boards. The side to move of
a start is re-derived by disc parity (with the other-side fallback), which is not
the chain's side after a pass. The loop therefore acts on board marginals with
relabelled sides.
\item[(iv)] \emph{Selection and support.} $G$'s \texttt{board\_valid} gate selects
starts. $G$'s samples outside $S_\pi$ (novel positions) are outside the
proposition, whose conclusion holds only on $S_\pi$.
\item[(v)] \emph{Which real distribution.} $\pi$ is the position frequency of
the seed games, counting every ply once. It is not the evaluation reference
(distinct held-out positions with seed and anchor positions removed;
Section~\ref{app:model}), against which coverage is measured.
\end{enumerate}
\end{remark}

\paragraph{Exact toy check.} In exact arithmetic on three toy game sets (a DAG,%
a 5-cycle, 12 random Othello games), $\pi K=\pi$ holds exactly with $0$
detailed-balance violations, and with noise on the DAG's forward kernel
$\|\hat\pi-\pi\|_1=0.121$ stays below the truncated bound $0.142$ of
Lemma~\ref{lem:perturb} (toy numbers, not study results).

\subsection{Toy model (illustration only)}\label{app:toy}\label{app:T-toy}

States $(h,k)$, height $h\in\{0,\dots,60\}$ in the role of $\phi$%
($h=60$ terminal), pattern $k\in\{0,\dots,39\}$, real law $P\propto1/(k+1)$
uniform in $h$. Forward kernels add one to $h$ and move $k$ locally (learned-like)
or uniformly (random), with no gate and terminal starts kept ($B=\kappa=0$); the
stationary kernel is MH with respect to $P$; the refit is a sharpened, blurred
pool histogram; $\lambda=\tfrac12$, $d=3$, $M=30{,}000$, 60 rounds. It illustrates%
Proposition~\ref{prop:drift}(e), Proposition~\ref{prop:anchor} and
Remark~\ref{rem:stationary}(i)--(ii) only (Table~\ref{tab:toy}).

\begin{table}[t]
\centering\scriptsize
\setlength{\tabcolsep}{2pt}
\caption{Toy model (illustration only, not study results), means over seeds 0--2
(opening $h<20$, rerun 2026-11-20); predictions in parentheses
($\lambda\cdot177/61$; $30+177/61$, observed $32.98$ over rounds 50--59).
Coverage: share of held-out real states per phase found among generator samples.
The toy does not reproduce the measured time scale or magnitudes.}
\label{tab:toy}\label{tab:T-toy}
\begin{tabular}{@{}lccc@{}}
\toprule
condition & $\Delta m$, r0$\to$1 & $m$, r59 & cov.\ open/mid/end\\
\midrule
$G$ alone & $-0.02$ & 30.2 & 0.39 / 0.36 / 0.38\\
unanch., learned & 1.45 (1.451) & 58.8 & 0.00 / 0.00 / 0.37\\
unanch., random & 1.44 (1.451) & 58.8 & 0.00 / 0.00 / 0.38\\
anch., learned & 1.45 (1.451) & 32.9 (32.90) & 0.93 / 0.97 / 0.98\\
unanch., stationary & $-0.01$ & 30.1 (30) & 0.67 / 0.67 / 0.67\\
anch., stationary & $-0.01$ & 30.0 (30) & 0.96 / 0.96 / 0.97\\
\bottomrule
\end{tabular}
\end{table}

\paragraph{Remaining gaps.} A2 and $\Gbar_t$, $B_t$, $\kappa_t$, $\theta_t$,%
$m_t$, $s^\star$, $P_q$ are measured only at the saved rounds (per-round $m_t$ and
$B_t$ are not recoverable); A1(c) is a code-inspection statement; phase mass is
not coverage, so the theory does not explain coverage within a phase,
differences between learned and random kernels, or model collapse in general;
inertia cannot be separated from refit error (Remark~\ref{rem:inertia}).
\section{Compute, hardware and reproducibility}\label{app:I}

Every recursive run used an NVIDIA L4 GPU (24\,GB): \emph{machine A}, a remote L4 server, or \emph{machine B}, a
cloud-notebook L4; work that needed no GPU ran on a laptop CPU. Table~\ref{tab:I-compute} gives hardware and logged
GPU time (\lab{descriptive}, except the bidirectional extension's hardware check, \lab{official}). G has 4,757,251 and%
T 4,808,772 parameters; budgets are in Appendix~\ref{app:C}. Code, configurations, per-round logs and the analysis%
reports will be released; WTHOR data remains under its own licence.%

\begin{table*}[t]
\centering
\footnotesize
\setlength{\tabcolsep}{3pt}
\caption{Hardware and logged GPU time per study (sums of per-round times from the run and session logs).}
\label{tab:I-compute}\label{tab:I-hardware}\label{tab:I-time}
\begin{tabular}{p{1.2in}p{2.4in}p{3.1in}}
\toprule
Study & Hardware & Logged time \\
\midrule
Predecessor study & An L4 server, two GPU windows; seeds 0--2 & 24 primary recursive runs 49.0\,h (two jobs in parallel on one L4); pilot tier 5.2\,h; calibration 1.4\,h; Stage A 7.3\,h; at least 63\,h in all \\ %
Main study & Machine A, seeds 5--11, each seed on one GPU type and host; foundation-model probe (14B model, bf16) on one A100-SXM4-40GB & 49 recursive runs 68.4\,h; shared round-0 fits 5.6\,h; E1 and E3 0.3\,h; incomplete closed-loop arm 0.8\,h; 75.1\,h in all on one L4 (probe not included) \\ %
Bidirectional extension & L4 on every round of every run (\lab{official}); machine A: Bidirectional T seeds 5--8, Phase-balanced T seed 5; machine B: Bidirectional T seeds 9--11, Phase-balanced T seeds 6--7 (unfinished) & Bidirectional T 2.33--2.44\,h per run (machine A), 2.63--2.72\,h (machine B); Phase-balanced T 2.50\,h (seed 5); backward-model fits about 22.5\,min per seed; 23.6\,h in all \\ %
Reversible extension & Machine A, seeds 5--7, one job at a time & 1.85, 1.64 and 1.65\,h (seeds 5--7); 5.1\,h in all \\ %
Corrected-kernel pilot & Laptop CPU (Stages 2--3); Stage 4 on machine A (planned on two L4s), an L4 on every record (\lab{validity check}) & Stage 2 3,341\,s, Stage 3 481\,s (CPU); Stage 4 corrected walks 6.03, 4.83, 4.75\,h, uncorrected 0.08, 0.10, 0.08\,h (seeds 5--7). The original design's projection (62.4\,h) exceeded the pre-set 24\,h limit, so chains per start set were cut to 500 before any Stage 4 data \\ %
\bottomrule
\end{tabular}
\end{table*}

\subsection{Audit notes}\label{app:I-audit}

An independent post-run code audit found the following, each verified against the code and archived run records. No
confirmatory verdict changes and no frozen code was modified (\lab{descriptive}, post hoc).

\begin{enumerate}
\item \emph{Follow-up real start sets contain seed-game positions.} The ``real held-out'' starts of the reversible
kernel check and the corrected-kernel pilot come from validation games, held out by game, not by position: 429, 436 and
446 of 2,000 starts per seed (reversible), and 115, 111 and 106 of 500 (pilot; up to symmetry, 114, 111, 105 exactly)
are seed-game positions; 0 to 3 per seed coincide with the evaluation reference. \emph{Impact:} descriptive inputs of
exploratory analyses; ``held out'' holds by game only, as the limitations state.

\item \emph{E3 shrinks the $k$-NN reference to the number of surviving chains} (for the learned $T$ at depth 20, 25 to
57 boards per seed instead of 2,000), which enlarges $k$-NN radii. \emph{Impact:} realism and coverage of $T$'s
surviving chains at large depths are not comparable with engine-applied chains or across depths; E3 is descriptive,
as the main text's depth table says.

\item \emph{Calibration reuse was not checked by a data hash.} The code compares training settings and games per
split, as the frozen rule specifies; the predecessor recorded no data hash. The counts match (10,184 / 1,273 / 1,274
games) and the main study's data hash equals the later amendments' hash for the same WTHOR 2018--2024 files.
\emph{Impact:} none found.

\item \emph{Admission checks in code are looser than the frozen rules.} The Shuffled-T check does not enforce its
frozen sample size and would keep a seed whose check was not logged; the bidirectional code treats a missing Stage A
record as passed, tests for an L4 by substring and checks comparison runs for completeness only; the pilot only flags a
duplicate or non-L4 seed. \emph{Impact:} none; every archived run satisfies the frozen rules (all 7 Shuffled-T checks
used 65,000 starts with mean TVs at most 0.0034 (move) and 0.0046 (board) against 0.05; all 7 Bidirectional-T runs
and their 21 comparison runs are complete on an L4; each pilot seed ran once on an L4, seed 7 on machine A, as
disclosed).

\item \emph{The reversible backward sampler can exceed its 16-proposal cap and undercounts proposals.} Batch size
follows the largest open cap, so while a cap-128 state is open a cap-16 state can draw up to 31; proposals after the
accepted one are not counted, and the certification-failure counter is never incremented (its 0 is not a
measurement). \emph{Impact:} the sampled predecessor has the same law on every path (first accepted i.i.d.\ proposal,
exact fallback), so only compute and bookkeeping change; the pilot's uncorrected kernel shares this code.

\item \emph{The reversible cross-seed kernel report omits frozen readouts} (realism, coverage per phase, middle and
terminal shares, per-step trajectory, bookkeeping). All are in the per-seed records, which will be released; Appendix~\ref{app:H}
reports the headline readouts. \emph{Impact:} none (the kernel check gates nothing).

\item \emph{The bidirectional amendment overstates the main study's pass convention.} It says a pass is never a chain
step there, but a chain from a forced-pass position starts with an accepted pass (Appendix~\ref{app:T}); E3's anchors
include 3 to 7 such positions per seed (of 2,000). \emph{Impact:} none; the bidirectional backward gate never accepts
a pass.
\end{enumerate}

\end{document}